\documentclass[letterpaper]{article}
\usepackage{aaai2027}
\nocopyright
\usepackage[hyphens]{url}
\usepackage{graphicx}
\usepackage{natbib}
\usepackage{caption}
\usepackage{amsmath}
\usepackage{multirow}
\usepackage{amssymb}

\usepackage{booktabs}

\usepackage{colortbl}

\title{ARStereo: Rethinking Monocular Geometry Priors for Zero-Shot Non-Lambertian Stereo Matching}
\author{
    Zhiyue Zhang\thanks{Equal contribution.},
    Muxin Liu\footnotemark[1],
    Xiaoyang Lyu,
    Xiaojuan Qi\corresponding
}
\affiliations{
    The University of Hong Kong
}

\begin{document}

\maketitle

\begin{abstract}
Recent stereo foundation models, enabled by large-scale training data and pretrained visual representations, have demonstrated strong zero-shot generalization across diverse scenes. Nevertheless, they remain unreliable on non-Lambertian surfaces, such as reflective and transparent objects, where view-dependent appearance makes binocular correspondence inherently ambiguous. Although targeted training data can improve performance in these challenging regions, excessive specialization may compromise the general matching capability of stereo foundation models. To address this challenge, we propose \textbf{ARStereo}, a framework that combines complementary model-level and data-level designs. At the model level, we introduce a Monocular-to-Stereo Adapter (M2SA), which transforms intermediate representations from a frozen monocular depth foundation model into multi-scale, matching-aware structural features before cost-volume construction. We further incorporate surface-consistency guidance into recurrent refinement, leveraging local geometric discrepancies between monocular and stereo estimates to guide disparity updates. Together, these designs enable the stereo network to exploit hierarchical geometric priors as effective complementary cues when binocular evidence is unreliable. At the data level, we construct the Ambiguous Regions Stereo (ARS) dataset, comprising 25K synthetic stereo pairs with diverse objects, non-Lambertian materials, and illumination conditions. By balancing ARS with general stereo training data, ARStereo improves matching in challenging regions while preserving broad zero-shot generalization. Experiments show that ARStereo achieves state-of-the-art performance on Booster and substantial improvements on reflective and transparent regions, while maintaining leading or competitive zero-shot accuracy on KITTI and Middlebury. Qualitative results further demonstrate robust generalization to in-the-wild non-Lambertian scenes.

\end{abstract}

\begin{links}
    \link{Code}{https://github.com/alexxx-yyer/ARStereo}
    \link{Dataset}{https://huggingface.co/datasets/AlexCheung1124/ARStereo-Dataset}
    \link{Website}{https://alexxx-yyer.github.io/ARStereo-page/}
\end{links}

\section{Introduction}

\begin{figure}[t!]
    \centering
    \includegraphics[width=\columnwidth]{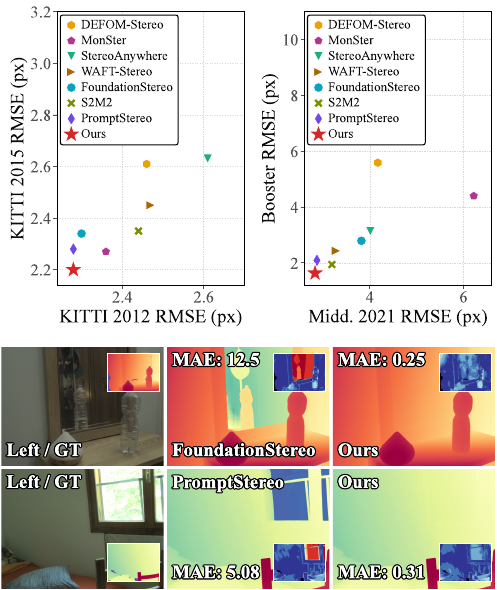}
    \caption{
    \textbf{Top:} Comparisons with SOTA stereo methods on KITTI~2012, KITTI~2015, Middlebury~2021, and Booster.
    \textbf{Bottom:} Visual comparison with FoundationStereo and PromptStereo on Booster. Our method performs robustly on non-Lambertian surfaces.
    }
    \label{fig:teaser}
\end{figure}

Stereo matching estimates dense disparity from rectified image pairs and enables metric depth recovery from camera calibration, supporting applications such as robot navigation~\cite{wang2026limits,han2026stereopolicy} and augmented reality~\cite{wang2023practical}. While recent end-to-end methods achieve strong benchmark performance~\cite{lipson2021raft,li2022practical,xu2023iterative,wang2024selective}, they often rely on in-domain training or fine-tuning. This limitation has motivated stereo foundation models~\cite{wen2025foundationstereo,min2025s2m2,wang2026promptstereo,wang2026waft} that leverage large-scale training data for robust zero-shot generalization without target domain adaptation.

Despite these advances, stereo foundation models remain unreliable on non-Lambertian surfaces, particularly reflective and transparent objects. Reflections, refractions, and view-dependent appearance violate cross-view correspondence assumptions, producing ambiguous matches and severe see-through errors that are difficult to correct during recurrent refinement (Figure~\ref{fig:teaser}, bottom). Although specialized training, fine-tuning, and monocular cues can improve such regions~\cite{liu2026optigeo}, excessive specialization may weaken general stereo capability. The key challenge is therefore to improve ambiguous-region matching while preserving broad zero-shot generalization.

Monocular depth foundation models~\cite{piccinelli2025unidepthv2,yang2024depth,bochkovskiy2025depth,liu2026foundationgeo,hu2024metric3d} provide complementary geometric cues without relying on cross-view appearance consistency. However, monocular geometry is not uniformly reliable: absolute depth predictions may suffer from scale ambiguity, local distortion, and incorrect depth ordering, whereas intermediate representations still preserve useful structural information and normalized local surface orientations remain informative~\cite{liu2026monocular}. This motivates using different forms of monocular geometry at different stages of stereo matching.

Based on this observation, we propose \textbf{ARStereo}, which exploits monocular geometry priors at two complementary stages of stereo matching. First, the \textit{Monocular-to-Stereo Adapter (M2SA)} transforms intermediate representations from a frozen monocular depth foundation model into multi-scale, matching-aware features before cost-volume construction,
providing structural cues when binocular correspondence is unreliable. Second, we introduce \textit{Surface-Consistency Guidance (SCG)} for recurrent refinement. Rather than directly imposing potentially inaccurate monocular depth, SCG compares the normalized surface normals derived from the monocular prior and the current stereo estimate, and uses their local geometric discrepancy to guide disparity updates.

At the data level, we construct the \textit{Ambiguous Regions Stereo (ARS)} dataset, comprising 25K synthetic stereo pairs with diverse objects, reflective and transparent materials, and illumination conditions. To separate physical geometry from illumination-dependent appearance, ARS organizes samples into illumination groups with fixed scene geometry and camera settings but varying lighting conditions. We balance ARS with general stereo training data, enabling the model to learn robust non-Lambertian matching without compromising its general matching capability. We further introduce the \textit{Relative Illumination-Consistency Error (RICE)} to quantify disparity variation across illumination conditions with fixed geometry.

Extensive zero-shot experiments demonstrate that ARStereo achieves state-of-the-art performance on Booster, reducing RMSE from the previous best of 1.94 to 1.63 and RICE from 0.40 to 0.24. It also delivers substantial improvements in reflective and transparent regions, while retaining leading or competitive accuracy on KITTI and Middlebury.

Our contributions are summarized as follows:
\begin{itemize}
    \item We propose \textbf{ARStereo}, a zero-shot stereo framework that improves matching on reflective and transparent surfaces while preserving strong generalization on conventional benchmarks.

    \item We introduce \textbf{M2SA} to convert intermediate monocular representations into multi-scale stereo features, and \textbf{SCG} to guide recurrent refinement with local surface-normal consistency.

    \item We construct the 25K-pair \textbf{ARS dataset} with diverse non-Lambertian materials and illumination conditions, and propose \textbf{RICE} to evaluate robustness under illumination changes.
\end{itemize}

\section{Related Work}

\paragraph{Deep Stereo Matching}
Early deep stereo methods use 3D convolutions for cost aggregation~\cite{kendall2017end,chang2018pyramid}, while later methods improve correspondence modeling with groupwise correlation, attention, and geometry encoding~\cite{guo2019group,xu2022attention,xu2023iterative}. Recurrent methods such as RAFT-Stereo~\cite{lipson2021raft} iteratively update disparity from multi-level correlation volumes, with subsequent works introducing adaptive lookup and selective refinement~\cite{li2022practical,wang2024selective,xu2025igev++}. More recently, stereo foundation models improve zero-shot generalization through large-scale training and pretrained representations~\cite{wen2025foundationstereo,min2025s2m2,wang2026promptstereo,wang2026waft}. ARStereo follows this generalizable cost-volume and recurrent-refinement paradigm, but focuses on regions with inherently ambiguous binocular evidence.

\paragraph{Monocular Geometry Priors for Stereo}
Monocular depth foundation models trained on large-scale data provide transferable geometric representations without relying on cross-view appearance consistency~\cite{yang2024depth,lin2025depth,wang2025moge,wang2026moge,hu2024metric3d,piccinelli2025unidepthv2,bochkovskiy2025depth,lyu2026streamingdepth}. Recent stereo methods exploit these priors in different forms: DEFOM-Stereo~\cite{jiang2025defom} incorporates monocular features and depth guidance, MonSter~\cite{cheng2025monster} aligns monocular depth to stereo disparity with a global scale and shift followed by per-pixel residual shifts, MGStereo~\cite{yao2025diving} registers relative monocular depth to disparity, GEAStereo~\cite{zhang2026geometry} injects a monocular disparity prior into the cost volume, Stereo Anywhere~\cite{bartolomei2025stereo} combines monocular and stereo cost volumes, and BridgeDepth~\cite{guan2025bridgedepth} aligns monocular context with stereo hypotheses. These methods fuse monocular depth or disparity values, which suffer from scale ambiguity and local geometric errors, or build matching features from a single fused feature map. In contrast, M2SA maps each ViT layer to its own pyramid level, and SCG compares only surface orientation between the prior and the current estimate.

\paragraph{Stereo Matching on Non-Lambertian Surfaces}
Reflective and transparent surfaces violate cross-view appearance consistency, producing ambiguous or missing correspondences. Booster~\cite{ramirez2022open,ramirez2023booster} provides a benchmark for these challenging materials, while recent methods improve performance through monocular priors, multi-layer disparity estimation, material-aware modeling, or specialized training data~\cite{bartolomei2025stereo,liu2025multi,bai2024cleardepth}. However, task-specific training may limit generalization, and existing datasets contain limited variation in geometry, materials, and illumination.

\section{Method}

\begin{figure*}[t]
    \centering
    \includegraphics[width=1.0\textwidth]{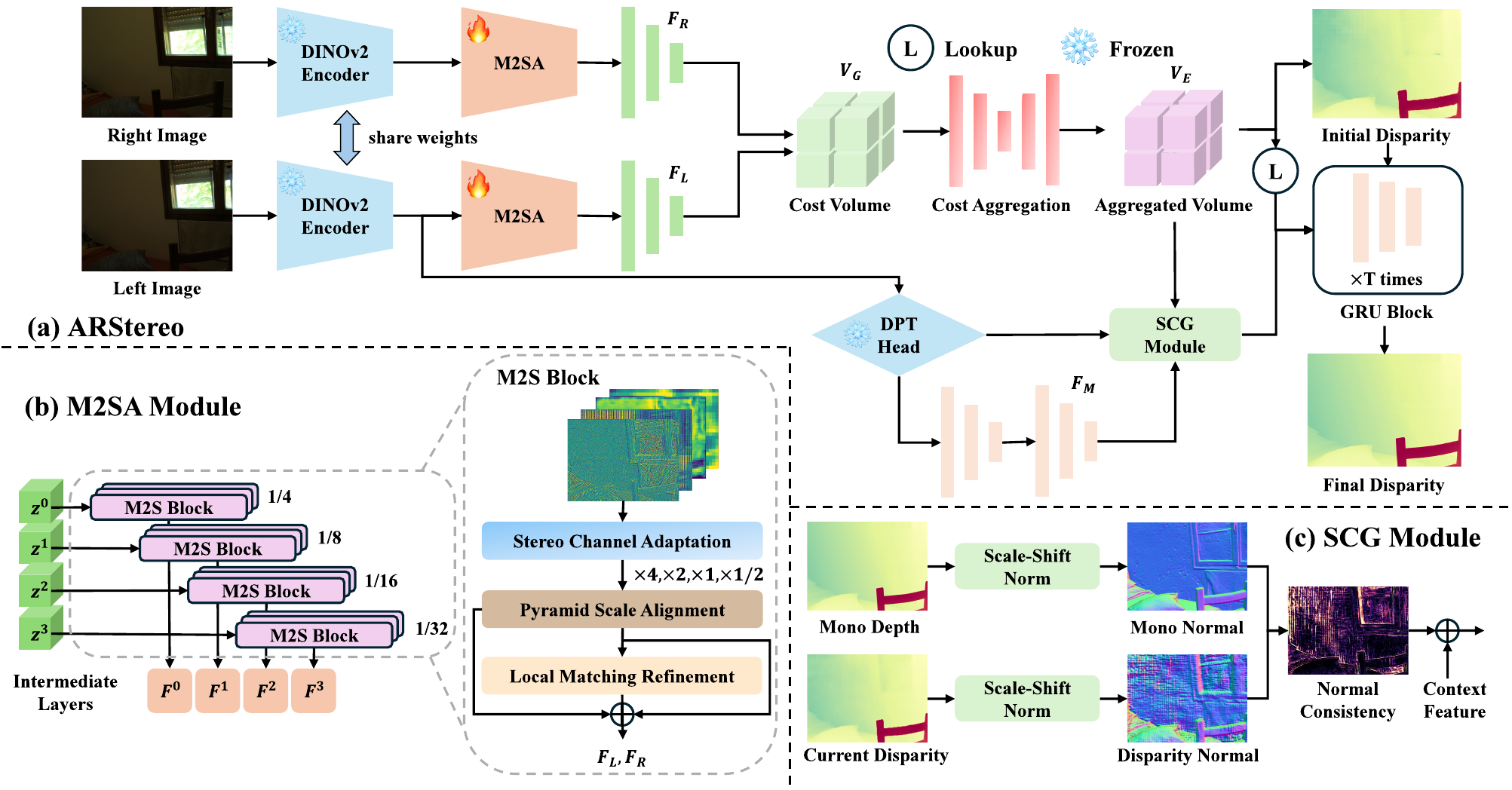}
    \caption{
        (a) Overview of ARStereo. The Monocular-to-Stereo Adapter (M2SA) converts the frozen encoder features (the DINOv2 ViT of DA3-Mono) into multi-scale matching-aware stereo features for cost-volume construction and initial disparity prediction, and the GRU refines the disparity under Surface-Consistency Guidance (SCG).
        (b) M2SA performs stereo channel adaptation, pyramid scale alignment, and local matching refinement on multi-level DA3-Mono features.
        (c) SCG fuses the normal discrepancy between the monocular and stereo branches into the context feature to guide each recurrent update.
        }
    \label{fig:architecture}
\end{figure*}

Figure~\ref{fig:architecture} shows the overall architecture, whose design follows from one observation about how a monocular prior should enter stereo matching. A monocular foundation model predicts relative inverse depth, related to disparity by a mapping that is neither known nor globally linear, so the common remedy of fitting a scale and a shift leaves residual error (see Appendix~\ref{sec:mono_alignment}). What survives this unknown mapping is not the depth value but the structure behind it: the intermediate representations before the depth head, and the local surface orientation after it. ARStereo therefore consumes the prior only in these two forms, and never as a depth value.

\subsection{Feature Extraction}
Given a stereo image pair $\mathbf{I}_L, \mathbf{I}_R \in \mathbb{R}^{3 \times H \times W}$, we employ DA3-Mono-Large~\cite{lin2025depth}, the monocular model of Depth Anything 3 built on a DINOv2 ViT, as a shared frozen encoder. Each view is encoded independently, without cross-view attention. For each view, the encoder extracts a set of intermediate features $\mathcal{Z}_L=\{\mathbf{z}_L^i\}_{i=0}^{3}$ and $\mathcal{Z}_R=\{\mathbf{z}_R^i\}_{i=0}^{3}$, which are routed into two branches. Both views feed the stereo matching branch described in Section~\ref{sec:m2sa}, while only the left view feeds the monocular prior branch.

In the monocular branch, the DPT head decodes $\mathcal{Z}_L$ into the relative inverse depth prior $\mathbf{d}_M$, which carries the geometry of the left view, and the monocular context feature $\mathbf{F}_M$, which carries the accompanying appearance evidence.

\subsection{Monocular-to-Stereo Adapter Module}
\label{sec:m2sa}

\begin{figure}[t]
    \centering
    \includegraphics[width=\columnwidth]{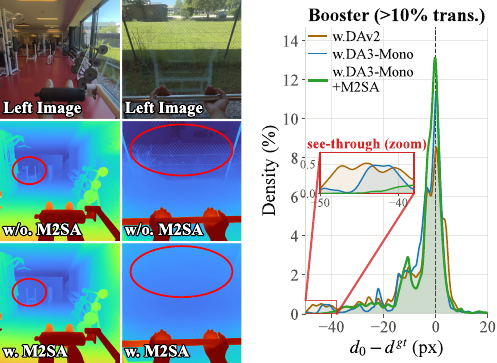}
    \caption{Effectiveness of our proposed M2SA module.
        \textbf{Left:} Zero-shot predictions on the Spatial Video Dataset (SVD)~\cite{izadimehr2025svd}.
        \textbf{Right:} Density of the initial disparity error $d_0-d^{gt}$ on Booster scenes with over 10\% transparent pixels. With M2SA, the model is more robust to specular mirrors and see-through glass.
    }
    \label{fig:m2sa_analysis_col_lr}
\end{figure}

The structural information the stereo branch needs is held in the encoder's intermediate layers, before the depth head collapses it into a single scale-ambiguous map. M2SA adapts these intermediate representations for multi-scale stereo matching.

Each of the four intermediate layers is handled by an independent block, in which the features $\mathbf{z}_v^i$ of view $v \in \{L, R\}$ are reshaped into a patch feature map $\mathbf{X}_v^i \in \mathbb{R}^{C_z \times H_p \times W_p}$ and converted into a stereo-oriented pyramid feature through three cascaded steps.

\paragraph{Stereo Channel Adaptation}
The cost volume is built by correlating features, so the representation must be one in which similarity indicates correspondence. A scale-specific convolution $\phi_i$ projects the features to the $C_i$ channels used by the stereo branch,

\begin{equation}
\mathbf{Y}_v^i = \phi_i(\mathbf{X}_v^i).
\label{eq:m2sa_sca}
\end{equation}

\paragraph{Pyramid Scale Alignment}
A resampling operator $\rho_i$ rescales the four levels by $\times 4$, $\times 2$, $\times 1$ and $\times 1/2$, producing feature maps at $1/4$, $1/8$, $1/16$ and $1/32$ of the input resolution, pairing the shallow layers that retain spatial detail with the
fine levels and the deep layers that carry semantics with the coarse ones,

\begin{equation}
\mathbf{P}_v^i = \rho_i(\mathbf{Y}_v^i).
\label{eq:m2sa_psa}
\end{equation}

\paragraph{Local Matching Refinement}
Resampling cannot create detail that a patch-level representation never had, and the finest levels are exactly where correspondence needs it. A residual convolution $\psi_i$ restores local high-frequency structure,

\begin{equation}
\mathbf{F}_v^i = \mathbf{P}_v^i + \psi_i(\mathbf{P}_v^i).
\label{eq:m2sa_lmr}
\end{equation}

Figure~\ref{fig:m2sa_analysis_col_lr} visualizes the effect of M2SA; its right panel examines the initial disparity $\mathbf{d}_0$ before refinement. On the Booster scenes with over 10\% transparent pixels, the signed error distribution $\mathbf{d}_0-\mathbf{d}^{gt}$ reveals a clear peak at $-50$ to $-40$ px, corresponding to the see-through effect caused by matching background regions. Upgrading the monocular backbone alone fails to remove this ambiguity, whereas M2SA largely suppresses it.

\subsection{Cost Filtering}
The adapted features are fused with shallow CNN features into matching descriptors $\mathbf{M}_L, \mathbf{M}_R \in \mathbb{R}^{C \times \frac{H}{4} \times \frac{W}{4}}$, from which we build a group-wise correlation volume $\mathbf{V}_G$ and an all-pairs volume $\mathbf{V}_A$~\cite{guo2019group,lipson2021raft} (definitions in Appendix~\ref{sec:impl}).

$\mathbf{V}_G$ is then aggregated by a 3D hourglass that takes the full multi-scale stereo pyramid $\{\mathbf{F}^i_L\}_{i=0}^{3}$ as guidance, so that the adapted monocular structure enters not only the matching costs but also their aggregation, yielding the geometry encoding volume $\mathbf{V}_E$~\cite{xu2023iterative}.

The initial disparity $\mathbf{d}_0$ is obtained by:

\begin{equation}
\mathbf{d}_0(\mathbf{p}) = \sum_{d=0}^{D_{\max}-1} d \cdot \mathrm{Softmax}_d \left( \mathcal{C}(\mathbf{V}_E)(d,\mathbf{p}) \right),
\label{eq:init_disp}
\end{equation}
where $\mathcal{C}(\cdot)$ is a 3D convolution that reduces $\mathbf{V}_E$ to a single logit per disparity hypothesis, and $D_{\max}$ is the maximum disparity of the cost volume.
Together with $\mathbf{V}_E$, the all-pairs volume $\mathbf{V}_A$ is organized into a multi-level correlation pyramid for local lookup during recurrent refinement.

\subsection{Iterative Refinement}
Following recurrent stereo methods~\cite{lipson2021raft,xu2023iterative}, we refine $\mathbf{d}_0$ iteratively, retrieving local matching evidence around the current disparity at each step; monocular cues enter only as surface-level guidance.

\paragraph{Recurrent State Initialization}
We initialize multi-scale recurrent states using stereo-aware features: at each scale $i$, the stereo-adapted and shallow stem features of both views form the left and right features $\mathbf{C}_L^i,\mathbf{C}_R^i$, and the right feature is warped toward the left view by $\mathbf{d}_0$ before fusion:
\begin{equation}
\mathbf{h}_0^i =
\phi_h^i\left(\left[\mathbf{C}_L^i,\ \mathcal{W}(\mathbf{C}_R^i,\mathbf{d}_0)\right]\right),
\quad i=0,1,2,3,
\label{eq:state_init}
\end{equation}
where $\mathcal{W}(\cdot)$ denotes disparity-based warping.

\paragraph{Surface-Consistency Guidance Module}
PromptStereo~\cite{wang2026promptstereo} aligns the monocular prior to the stereo estimate with a scale and shift, and guides the recurrent update with their depth residual $|\mathbf{d}_M-\mathbf{d}_t|$. We find, however, that relative and metric depth are not related by a linear transform, so such residuals are misleading. SCG therefore discards the depth-valued content of the monocular branch and forwards only what survives the unknown mapping---local surface orientation and the semantic context that accompanies it---to the recurrent update.

The monocular prior $\mathbf{d}_M$ and the current disparity $\mathbf{d}_t$ are first placed on a common scale by a robust normalization,
\begin{equation}
\hat{\mathbf{d}} = \frac{\mathbf{d} - s(\mathbf{d})}{a(\mathbf{d})},
\label{eq:norm}
\end{equation}
where $s(\cdot)$ is the median and $a(\cdot)$ the mean absolute deviation from it, and are then converted at $1/4$ resolution into pseudo-normal fields $\mathbf{n}_M = \Phi_n(\hat{\mathbf{d}}_M)$ and $\mathbf{n}_t = \Phi_n(\hat{\mathbf{d}}_t)$ by
\begin{equation}
\Phi_n(\mathbf{d}) = \mathrm{norm}\big(-\kappa\nabla\mathbf{d},\,1\big),
\label{eq:normals}
\end{equation}
where $\nabla$ is a finite-difference spatial gradient, $\mathrm{norm}(\cdot)$ scales a vector to unit length, and $\kappa$ is a learnable global scalar.

Their cosine distance yields a per-pixel surface inconsistency map, which is embedded together with the monocular context feature into the guidance feature:

\begin{align}
\mathbf{D}^t_N(\mathbf{p})
& = 1 - \big\langle \mathbf{n}_M(\mathbf{p}), \mathbf{n}_t(\mathbf{p}) \big\rangle ,
\label{eq:normal_disc}\\
\mathbf{G}^t_M
& = \phi_g\big([\,\mathbf{F}_M,\; \mathbf{D}^t_N\,]\big) ,
\label{eq:guidance}
\end{align}
where $[\cdot,\cdot]$ denotes channel-wise concatenation and $\phi_g$ is a two-layer convolutional block whose output matches the hidden dimension of the recurrent update block.
A small $\mathbf{D}^t_N$ means that the stereo disparity and the monocular prior agree on the local surface orientation, while a large value marks geometrically inconsistent regions. $\mathbf{G}^t_M$ is injected into the recurrent update block at every iteration.

Orientation survives the unknown depth distortion of the prior: after Eq.~\eqref{eq:norm}, an increasing distortion only rescales the local slope, so for a correct $\mathbf{d}_t$ even a twofold rescaling gives $\mathbf{D}^t_N\le 0.06$, whereas opposite slopes give up to 2 (derivation in Appendix~\ref{sec:scg_geometry}). A large $\mathbf{D}^t_N$ thus marks a genuine conflict: it tells the GRU where to correct, and the stereo evidence decides how.

\paragraph{GRU Update}
At each iteration, stereo matching evidence is retrieved by sampling local neighborhoods with radius $r$ from the multi-level pyramids of $\mathbf{V}_E$ and $\mathbf{V}_A$ around the current disparity $\mathbf{d}_t$, and encoded together with $\mathbf{d}_t$ into a stereo motion feature $\mathbf{G}_S^t$~\cite{lipson2021raft,xu2023iterative}. The recurrent update block receives both the monocular surface guidance $\mathbf{G}_M^t$ and the stereo motion feature $\mathbf{G}_S^t$, and updates the hidden state at the finest scale through a gated residual rule (the full formulation is provided in Appendix~\ref{sec:impl}):
\begin{align}
\mathbf{h}_{t+1}^0
&=
\mathrm{GRU}\left(\mathbf{h}_t^0,\ \mathrm{Up}(\mathbf{h}_{t+1}^1),\ \mathbf{G}_M^t,\ \mathbf{G}_S^t\right),
\label{eq:gru}\\
\mathbf{d}_{t+1}
&=
\mathbf{d}_t + \phi_d(\mathbf{h}_{t+1}^0).
\label{eq:disp_update}
\end{align}

The final disparity is upsampled to the input resolution using a learned convex upsampling mask predicted from the finest hidden state.

\subsection{Loss Function}

The initial disparity $\mathbf{d}_0$ and the refined disparities $\{\mathbf{d}_t\}_{t=1}^{T}$ are supervised by the ground truth $\mathbf{d}^{gt}$ through a Smooth-$L_1$ loss $\mathcal{L}_{init}$ and an exponentially weighted $L_1$ sequence loss $\mathcal{L}_{seq}$, following RAFT-Stereo~\cite{lipson2021raft} (definitions in Appendix~\ref{sec:impl}).

To encourage local geometric consistency, we further add a surface-normal loss on the final prediction:
\begin{equation}
\mathcal{L}_{shape} = \frac{1}{N} \sum_{\mathbf{p}}
\Big( 1 - \big\langle \Phi_n(\mathbf{d}_T)(\mathbf{p}),\,
\Phi_n(\mathbf{d}^{gt})(\mathbf{p}) \big\rangle \Big),
\end{equation}
where $\Phi_n$ is the operator of Eq.~\eqref{eq:normals} with $\kappa=1$, applied at full resolution, and the sum runs over the $N$ valid pixels.
The total loss is
\begin{equation}
\mathcal{L} = \mathcal{L}_{init} + \mathcal{L}_{seq} + \lambda_s \mathcal{L}_{shape},
\label{eq:total_loss}
\end{equation}
where $\lambda_s$ is linearly warmed up during early training to avoid unstable normal supervision from noisy early predictions.

\subsection{Ambiguous Regions Stereo Dataset}
\label{sec:ars}

We construct the Ambiguous Regions Stereo (ARS) dataset to address the scarcity of densely supervised stereo training data for non-Lambertian surfaces. ARS focuses on materials that are underrepresented in existing synthetic datasets: mirrors, glass, transparent objects, and highly specular surfaces.

\paragraph{Rendering}
Scenes are procedurally generated with Infinigen~\cite{infinigen2023infinite,infinigen2024indoors,raistrick2026procfunc,joshi2025infinigenarticulated}, and all images are rendered with Blender Cycles, whose path tracing resolves reflection and transmission per ray. Mirrors and glass thus appear differently in the two cameras at the same surface point, so photometric consistency fails at exactly these pixels.

\paragraph{Illumination Groups}
The appearance of non-Lambertian surfaces is strongly coupled with illumination: even with unchanged geometry and camera parameters, lighting changes alter reflection and transmission patterns and make photometric correspondence unreliable. We therefore organize ARS into illumination groups. For each fixed scene and camera configuration we render up to eight rectified pairs under different lighting, all sharing the same disparity and normal maps, so that illumination is the only varying factor within a group. This strategy promotes geometrically consistent matching rather than overfitting to lighting-specific non-Lambertian appearances (details in Appendix~\ref{sec:ars_details}).

\section{Experiments}

\begin{table*}[t]
\centering
\newcommand{\arsTwoRowCenter}[1]{\raisebox{-0.55\normalbaselineskip}[0pt][0pt]{#1}}
\newcommand{\arsThreeRowCenter}[1]{\raisebox{-1.10\normalbaselineskip}[0pt][0pt]{#1}}
{
\small
\setlength{\tabcolsep}{2.0pt}
\begin{tabular}{l|cccccccccc|cccccc}
\hline
\arsThreeRowCenter{Method} & \multicolumn{10}{c|}{Booster (Q)} & \multicolumn{6}{c}{KITTI 2012 (Refl.)} \\
\cline{2-17}
 & \multicolumn{2}{c}{RMSE} & \multicolumn{2}{c}{EPE} & \multicolumn{2}{c}{BP-3} & \multicolumn{2}{c}{BP-4} & \multicolumn{2}{c|}{RICE} & \multicolumn{2}{c}{RMSE} & \multicolumn{2}{c}{EPE} & \multicolumn{2}{c}{BP-3} \\
 & All & Noc & All & Noc & All & Noc & All & Noc & All & Noc & All & Noc & All & Noc & All & Noc \\
\hline
Selective-IGEV~\cite{wang2024selective} & 9.34 & 9.36 & 4.12 & 4.20 & 14.18 & 14.12 & 12.87 & 12.87 & 2.51 & 2.54 & 4.94 & 6.75 & 2.55 & 3.39 & 16.56 & 21.40 \\
StereoAnywhere~\cite{bartolomei2025stereo} & 3.13 & 2.93 & 1.47 & 1.38 & 7.01 & 6.50 & 5.93 & 5.59 & 1.76 & 1.70 & 2.16 & 2.80 & 1.01 & 1.38 & 5.93 & 8.14 \\
DEFOM-Stereo~\cite{jiang2025defom} & 5.59 & 5.58 & 2.54 & 2.56 & 8.94 & 8.87 & 7.94 & 7.96 & 1.36 & 1.37 & 4.67 & 6.80 & 2.21 & 3.17 & 13.25 & 18.94 \\
StereoAnything~\cite{guo2024stereo} & 8.31 & 8.25 & 3.99 & 3.94 & 16.73 & 16.03 & 14.33 & 13.77 & 1.94 & 1.95 & 2.79 & 3.37 & 1.32 & 1.59 & 8.75 & 10.45 \\
MonSter~\cite{cheng2025monster} & 4.40 & 4.28 & 2.04 & 2.00 & 10.77 & 10.24 & 8.74 & 8.38 & 1.35 & 1.35 & 1.95 & 2.41 & 0.85 & 1.04 & 4.47 & 5.33 \\
SMoE-Stereo~\cite{wang2025learning} & 8.90 & 8.79 & 4.63 & 4.59 & 17.54 & 17.04 & 14.99 & 14.73 & 2.35 & 2.25 & 3.65 & 4.67 & 1.86 & 2.34 & 12.23 & 16.86 \\
MGStereo~\cite{yao2025diving} & 4.57 & 4.43 & 2.15 & 2.11 & 7.95 & 7.64 & 6.93 & 6.73 & 1.22 & 1.19 & 4.28 & 5.87 & 2.05 & 2.76 & 13.42 & 17.71 \\
IGEV++~\cite{xu2025igev++} & 10.42 & 9.51 & 4.23 & 4.15 & 13.72 & 13.24 & 12.49 & 12.10 & 2.60 & 2.50 & 5.70 & 7.63 & 2.94 & 3.87 & 17.94 & 23.47 \\
FoundationStereo~\cite{wen2025foundationstereo} & 2.79 & 2.59 & 0.98 & 0.97 & \textit{3.18} & \textit{3.12} & \textit{2.81} & \textit{2.79} & 0.65 & 0.66 & \textit{1.75} & \textit{2.21} & \underline{0.69} & \underline{0.91} & \underline{2.96} & \textbf{3.61} \\
S2M2~\cite{min2025s2m2} & \underline{1.94} & \underline{1.63} & \textit{0.77} & \textit{0.69} & 4.93 & 4.45 & 3.91 & 3.53 & \underline{0.40} & \underline{0.34} & 1.80 & 2.29 & 0.81 & 1.02 & 4.15 & 4.92 \\
PromptStereo~\cite{wang2026promptstereo} & \textit{2.09} & \textit{1.89} & \underline{0.72} & \underline{0.67} & \underline{3.12} & \underline{2.81} & \underline{2.63} & \underline{2.44} & \textit{0.47} & \textit{0.45} & \underline{1.69} & \underline{2.18} & \underline{0.69} & \textit{0.92} & \textit{3.09} & \textit{3.86} \\
WAFT-Stereo~\cite{wang2026waft} & 2.43 & 2.21 & 0.88 & 0.83 & 3.67 & 3.48 & 2.98 & 2.87 & 0.58 & 0.55 & 1.82 & 2.24 & \textit{0.73} & \textit{0.92} & 3.31 & 4.13 \\
\textbf{ARStereo (Ours)} & \textbf{1.63} & \textbf{1.38} & \textbf{0.58} & \textbf{0.52} & \textbf{2.85} & \textbf{2.55} & \textbf{2.26} & \textbf{2.06} & \textbf{0.24} & \textbf{0.22} & \textbf{1.64} & \textbf{2.11} & \textbf{0.68} & \textbf{0.90} & \textbf{2.75} & \underline{3.64} \\
\hline
\end{tabular}
}
\caption{Zero-shot generalization results on Booster and the reflective regions of KITTI 2012. Top three per column in \textbf{bold}, \underline{underlined}, and \textit{italic}; ties share a mark.}
\label{tab:booster_kitti}
\end{table*}

\begin{table}[t]
\centering
\newcommand{\arsTwoRowCenter}[1]{\raisebox{-0.55\normalbaselineskip}[0pt][0pt]{#1}}
\newcommand{\arsThreeRowCenter}[1]{\raisebox{-1.10\normalbaselineskip}[0pt][0pt]{#1}}
{
\small
\setlength{\tabcolsep}{1.0pt}
\begin{tabular}{l|cc|cc|cc|cc}
\hline
\arsTwoRowCenter{Method} & \multicolumn{2}{c|}{KITTI 12} & \multicolumn{2}{c|}{KITTI 15} & \multicolumn{2}{c|}{Midd. 2021} & \multicolumn{2}{c}{Midd.} \\
 & All & Noc & All & Noc & All & Noc & All & Noc \\
\hline
Selective-IGEV & 2.96 & 2.67 & 3.05 & 2.96 & 4.21 & 3.45 & 3.52 & 2.77 \\
StereoAnywhere & 2.61 & 2.48 & 2.63 & 2.60 & 4.01 & 3.56 & 2.27 & 1.96 \\
DEFOM-Stereo & 2.46 & 2.31 & 2.61 & 2.59 & 4.17 & 3.75 & 1.90 & 1.55 \\
StereoAnything & 2.49 & 2.33 & 2.57 & 2.53 & 6.71 & 5.82 & 2.26 & 1.87 \\
MonSter & \textit{2.36} & \textit{2.20} & \underline{2.27} & \underline{2.24} & 6.22 & 5.89 & 1.91 & 1.60 \\
SMoE-Stereo & 2.51 & 2.35 & 2.66 & 2.62 & 9.94 & 8.45 & 2.63 & 2.20 \\
MGStereo & 2.52 & 2.36 & 2.73 & 2.68 & 5.20 & 4.20 & 2.11 & 1.76 \\
IGEV++ & 3.31 & 3.03 & 3.25 & 3.19 & 5.77 & 4.77 & 3.50 & 2.91 \\
FoundationStereo & \underline{2.30} & \underline{2.16} & 2.34 & 2.31 & 3.82 & 3.53 & 2.18 & \textit{1.47} \\
S2M2 & 2.44 & 2.27 & 2.35 & 2.32 & \textit{3.19} & \textit{2.89} & \textbf{1.62} & \textbf{1.30} \\
PromptStereo & \textbf{2.28} & \textbf{2.14} & \textit{2.28} & \textit{2.25} & \underline{2.87} & \underline{2.60} & \underline{1.82} & \underline{1.32} \\
WAFT-Stereo & 2.47 & 2.34 & 2.45 & 2.42 & 3.28 & 3.01 & \textit{1.86} & 1.54 \\
\textbf{ARStereo (Ours)} & \textbf{2.28} & \textbf{2.14} & \textbf{2.20} & \textbf{2.17} & \textbf{2.83} & \textbf{2.56} & 2.00 & 1.58 \\
\hline
\end{tabular}
}
\caption{Zero-shot generalization results on KITTI 2012, KITTI 2015, Middlebury 2021, and Middlebury v3 (Midd., Q). RMSE over all valid (All) and non-occluded (Noc) pixels; lower is better. Top three per column in \textbf{bold}, \underline{underlined}, and \textit{italic}; ties share a mark.}
\label{tab:kitti_middlebury}
\end{table}

\begin{figure*}[t]
\centering
\includegraphics[width=1.0\textwidth]{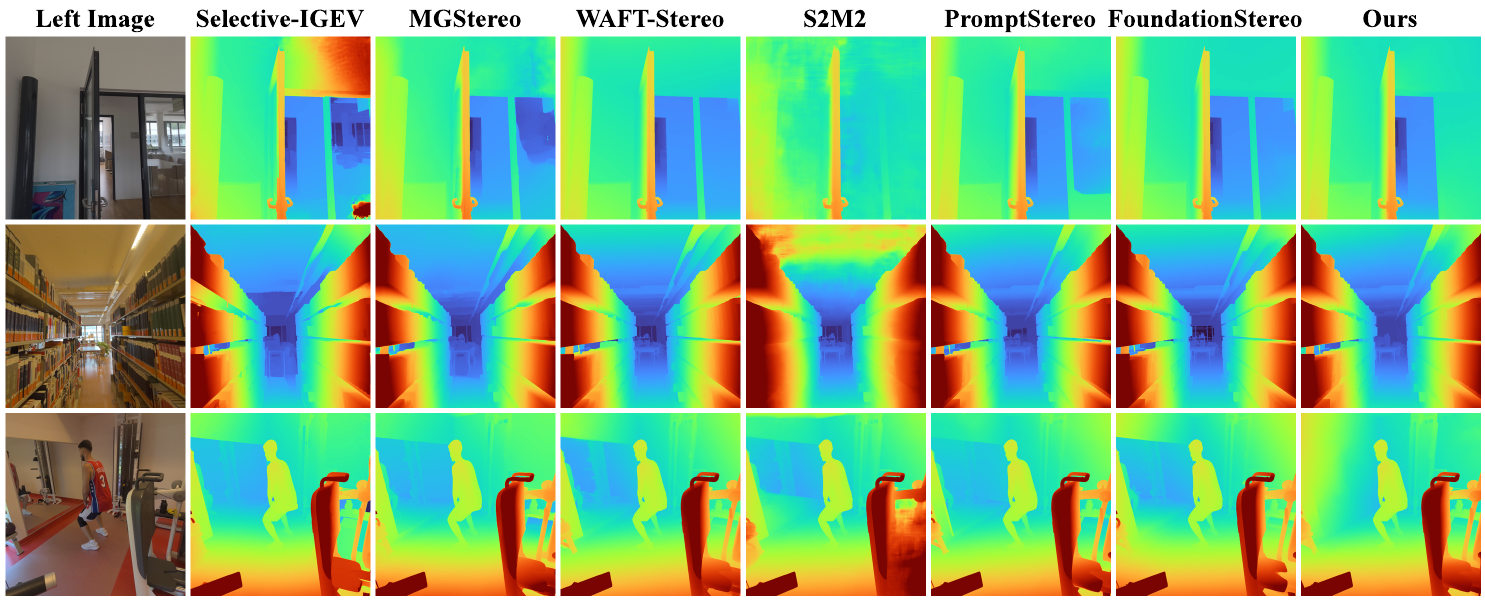}
\caption{Zero-shot qualitative comparison on the SVD dataset captured by Apple Vision Pro, using each method's best checkpoint trained on mixed datasets.}
\label{fig:Qualitative_Comparison_SVD}
\end{figure*}

\begin{table}[t]
\centering
{\small
\setlength{\tabcolsep}{4pt}
\begin{tabular}{c|cccc|ccc}
\hline
\multirow{2}{*}{Row} & \multicolumn{4}{c|}{Components} & \multicolumn{3}{c}{Booster (Q)} \\
 & ARS & DA3-Mono & M2SA & SCG & All & Trans & RICE \\
\hline
1 &            &            &            &            & 2.10 & 6.25 & 0.55 \\
2 & \checkmark &            &            &            & 1.98 & 4.97 & 0.49 \\
3 & \checkmark & \checkmark &            &            & 1.84 & 4.68 & 0.43 \\
4 & \checkmark &            & \checkmark &            & 1.86 & 4.61 & 0.34 \\
5 & \checkmark & \checkmark & \checkmark &            & 1.65 & 4.39 & \textbf{0.24} \\
6 & \checkmark & \checkmark &            & \checkmark & 1.67 & 4.18 & 0.26 \\
7 &            & \checkmark & \checkmark & \checkmark & 1.96 & 5.42 & 0.48 \\
8 & \checkmark & \checkmark & \checkmark & \checkmark & \textbf{1.63} & \textbf{4.14} & \textbf{0.24} \\
\hline
\end{tabular}}
\caption{Ablation study of training data and modules. Row 8 is our full model. RMSE over all valid (All) and transparent (Trans) pixels, and RICE; lower is better, best in \textbf{bold}.}
\label{tab:ablation_orthogonal}
\end{table}

\begin{table}[t]
\centering
{\small
\setlength{\tabcolsep}{3pt}
\begin{tabular}{c|l|cc}
\hline
Row & Setting & KITTI 15 & Midd. 21 \\
\hline
1 & Full M2SA                           & \textbf{2.15} & \textbf{2.54} \\
2 & \quad w/o Local Matching Refinement & 2.16 & 2.60 \\
3 & \quad w/o Pyramid Scale Alignment   & 2.25 & 2.56 \\
\hline
\end{tabular}}
\caption{Ablation study of M2SA design. Each ``w/o'' row removes one sub-stage of the M2SA block. We report RMSE over non-occluded pixels. Best result per column in \textbf{bold}.}
\label{tab:ablation_m2sa}
\end{table}

\subsection{Implementation Details}
ARStereo is trained on 4 NVIDIA RTX 3090 GPUs with a mixture of ARS and existing stereo datasets, including Scene Flow~\cite{mayer2016large}, FSD~\cite{wen2025foundationstereo}, CREStereo~\cite{li2022practical}, Falling Things~\cite{tremblay2018falling}, TranScene~\cite{liu2025multi}, and Virtual KITTI 2~\cite{cabon2020virtual}, with mixing ratios given in Appendix~\ref{sec:additional_training_details}. All trainable modules are trained from scratch for 200K steps (3--4 days) using the AdamW optimizer and a one-cycle learning rate schedule with a peak learning rate of $2\times10^{-4}$ and a total batch size of 8. Following RAFT-Stereo~\cite{lipson2021raft}, we apply standard data augmentations (detailed in Appendix~\ref{sec:additional_training_details}) with a crop size of $384\times768$, and use 16 iterations during training and 32 during inference.
\subsection{Benchmark Datasets and Metrics}

\paragraph{Evaluation Datasets}
We evaluate on five benchmarks: \textbf{Booster}~\cite{ramirez2022open,ramirez2023booster} with specular and transparent indoor scenes, the driving scenes of \textbf{KITTI 2012}~\cite{geiger2012we} and \textbf{KITTI 2015}~\cite{menze2015object} with sparse ground truth, and the high-resolution indoor pairs of \textbf{Middlebury v3} and \textbf{Middlebury 2021}~\cite{scharstein2014high}. Booster and Middlebury v3 are evaluated at quarter resolution (Q).

\paragraph{Evaluation Metrics}
``EPE'' and ``RMSE'' compute the mean absolute error and root mean square error, respectively, while ``BP-n'' measures the percentage of pixels whose absolute disparity error exceeds n pixels. We report results over all valid pixels (All) and non-occluded pixels (Noc).

These accuracy metrics do not measure how sensitive a prediction is to illumination alone. For a scene observed under $L$ illuminations with fixed geometry and camera settings, let $d_l(\mathbf{p})$ be the disparity predicted at pixel $\mathbf{p}$ under the $l$-th illumination. We define the Relative Illumination-Consistency Error (RICE) as

\begin{equation}
\mathrm{RICE} = \frac{100}{N} \sum_{\mathbf{p}} \sqrt{ \frac{1}{L}
\sum_{l=1}^{L} \left( \log d_l(\mathbf{p}) - \overline{\log d}(\mathbf{p}) \right)^2},
\label{eq:rice}
\end{equation}
where $\overline{\log d}(\mathbf{p})$ is the mean of $\log d_l(\mathbf{p})$ over the $L$ illuminations (predictions are clamped to $\epsilon=10^{-6}$), averaged over the $N$ pixels that stay valid under every illumination. The logarithm makes RICE invariant to a uniform rescaling of the predictions at a pixel, so it isolates illumination-induced variation and requires no ground truth. RICE therefore measures consistency rather than correctness: a prediction that is equally wrong under every illumination also scores low, so we always read it together with RMSE; over-smoothing barely lowers it (Appendix~\ref{sec:rice_details}). We compute RICE for each multi-illumination scene in Booster and average across scenes.

\subsection{Zero-Shot Generalization Comparison}
We compare ARStereo with twelve recent state-of-the-art stereo methods in a zero-shot setting, evaluating all of them from their officially released best checkpoints under an identical protocol.

\paragraph{Non-Lambertian Benchmarks}
On Booster and the reflective regions of KITTI 2012 (Table~\ref{tab:booster_kitti}), where specular and transparent surfaces render binocular correspondence ambiguous, ARStereo ranks first. The lowest RMSE shows that our model is more precise on non-Lambertian surfaces, and together with it, the lowest RICE indicates that the predictions are anchored to scene geometry rather than to the appearance under a particular lighting condition.

\paragraph{Conventional Benchmarks}
On standard benchmarks (Table~\ref{tab:kitti_middlebury}), ARStereo ranks first on KITTI 2015 and Middlebury 2021, ties with PromptStereo for first on KITTI 2012, and remains competitive on Middlebury v3, where S2M2 is best, showing that adapting monocular geometry priors toward ambiguous regions does not compromise zero-shot generalization on conventional scenes.

\paragraph{In-the-Wild Generalization}
Figure~\ref{fig:Qualitative_Comparison_SVD} presents in-the-wild generalization on SVD~\cite{izadimehr2025svd}, captured with an Apple Vision Pro. Although several methods show strong zero-shot generalization, ARStereo more consistently reconstructs ambiguous regions in real-world scenes. More in-the-wild evaluations on Flickr1024~\cite{wang2019flickr1024} are provided in Appendix~\ref{sec:qual}.

\subsection{Ablation Study}

\paragraph{Module Effectiveness}
In the crossed ablation of Table~\ref{tab:ablation_orthogonal}, rows without DA3-Mono use Depth Anything V2 (DAv2)~\cite{yang2024depth}; $\mathbf{F}_M$ enters the GRU in every row, rows without SCG keep PromptStereo's depth residual, and $\mathcal{L}_{shape}$ is used only in Rows 6--8. On top of ARS alone (Row 2), M2SA lowers RICE (Row 4) more than a stronger monocular backbone does (Row 3), and combining the two (Row 5) reaches the best RICE. The adapter is what converts a stronger monocular prior into matching-aware features: DA3-Mono by itself delivers only part of the gain, and M2SA is already effective on the weaker DAv2 backbone.

SCG improves accuracy on transparent and reflective surfaces both without and with M2SA (Row~3 to~6 and Row~5 to~8), and makes the prediction markedly more stable under illumination changes (Row~3 to~6). Swapping the depth residual for $\mathbf{D}_N$ alone, without $\mathcal{L}_{shape}$, already lowers Trans RMSE from 4.39 (Row~5) to 4.17, so the gain stems from the normal-discrepancy cue itself. Where binocular evidence is ambiguous, the disparity is therefore anchored to a plausible surface shape.

\paragraph{Data Effectiveness}
ARS contributes in two complementary ways (Table~\ref{tab:ablation_orthogonal}). First, even without any architectural change (Row 1 to Row 2), it markedly improves the transparent and reflective regions by exposing the model to non-Lambertian appearances. Second, illumination robustness emerges only from the coupling of data and architecture: with all modules but without ARS (Row 7), RICE stays close to the data-only setting (Row 2), and only enabling both (Row 8) reaches the best RICE. ARS also preserves conventional accuracy: the All/Noc RMSE on KITTI 2015 and Middlebury 2021 is 2.20/2.17 and 2.83/2.56 with it (Row 8), versus 2.21/2.18 and 2.84/2.57 without it (Row 7). PromptStereo and FoundationStereo fine-tuned on our mixture improve but still trail ARStereo (Appendix~\ref{sec:data_vs_arch}).

\paragraph{M2SA Design}
Table~\ref{tab:ablation_m2sa} removes each sub-stage individually, using the ARS+DA3-Mono+M2SA configuration. The two operations are complementary in scope: pyramid scale alignment dominates where the disparity range is wide, local matching refinement where fine structures dominate.

\section{Conclusion}
We propose ARStereo, a zero-shot stereo matching framework that extends stereo foundation models to non-Lambertian surfaces. M2SA turns intermediate monocular representations into multi-scale stereo features, unlocking the latent matching capability of the prior. SCG converts the monocular prior into a surface-normal consistency cue that guides recurrent refinement in ill-posed regions. We further construct the ARS dataset for multi-lighting non-Lambertian training and introduce the RICE metric to quantify illumination robustness. Experiments show state-of-the-art performance on non-Lambertian surfaces and strong zero-shot generalization across datasets. Our work demonstrates the effectiveness of properly incorporating monocular geometry priors into stereo matching.

\bibliography{aaai2027}

\clearpage
\appendix
\section{Implementation Details}
\label{sec:impl}

\subsection{Network Architecture}
This section completes the equations that are given in compressed form in the main text, namely the matching descriptors and cost volumes, the recurrent state initialization, the gated GRU update, and the loss terms.

\paragraph{Matching Descriptors and Initial Disparity}
At this stage the Monocular-to-Stereo Adapter (M2SA) of Section~\ref{sec:m2sa} has already produced the multi-scale stereo-adapted features $\{\mathbf{F}_L^i,\mathbf{F}_R^i\}_{i=0}^{3}$, where level $i=0$ is the finest, at $1/4$ of the input resolution.
Before cost-volume construction, the finest stereo-adapted features are fused with shallow CNN features to obtain matching descriptors:
\begin{equation}
    \mathbf{M}_L=\eta\left(\left[\mathbf{F}_L^0, \mathbf{S}_L\right]\right), \quad \mathbf{M}_R=\eta\left(\left[\mathbf{F}_R^0, \mathbf{S}_R\right]\right),
\end{equation}
where $\mathbf{S}_L$ and $\mathbf{S}_R$ denote shallow features extracted from the left and right images, $[\cdot,\cdot]$ denotes channel-wise concatenation, and $\eta(\cdot)$ is a convolutional descriptor projection.

The descriptors are correlated along the epipolar line to form the two cost volumes used in the main text. For the group-wise correlation volume, the $C$ channels of each descriptor are evenly split into $N_g$ groups, $\mathbf{M}_v=[\mathbf{M}_v^1,\dots,\mathbf{M}_v^{N_g}]$ with $v\in\{L,R\}$, and each group is correlated independently:

\begin{equation}
    \mathbf{V}_G(g, d, \mathbf{p})=\frac{N_g}{C}\left\langle\mathbf{M}_L^g(\mathbf{p}), \mathbf{M}_R^g(\mathbf{p}-(d, 0))\right\rangle,
\end{equation}
where $\mathbf{p}=(x,y)$ indexes a pixel at $1/4$ resolution, $d$ runs over the disparity candidates at that resolution, and $\langle\cdot,\cdot\rangle$ is the inner product over the channels of a group.

The all-pairs volume keeps the full inner product without grouping,

\begin{equation}
    \mathbf{V}_A(d, \mathbf{p})=\left\langle\mathbf{M}_L(\mathbf{p}), \mathbf{M}_R(\mathbf{p}-(d, 0))\right\rangle,
\end{equation}
and is not passed through the hourglass, so that the recurrent updates can retrieve raw descriptor similarity at any disparity as a complement to the aggregated volume $\mathbf{V}_E$ defined below.

The group-wise correlation volume $\mathbf{V}_G$ is aggregated by a lightweight 3D hourglass network $\mathcal{H}_{3D}$ with multi-scale stereo features as guidance:

\begin{equation}
    \mathbf{V}_E=\mathcal{H}_{3 D}\left(\mathbf{V}_G,\left\{\mathbf{F}_L^i\right\}_{i=0}^3\right) .
\end{equation}
$\mathcal{H}_{3D}$ is a 3D encoder--decoder over the cost volume, in which the stereo pyramid feature $\mathbf{F}_L^i$ of matching resolution modulates the volume at each stage. The initial disparity $\mathbf{d}_0$ is then regressed from $\mathbf{V}_E$ as in Eq.~\eqref{eq:init_disp}.

\paragraph{Recurrent State Initialization}
For each scale $i$, the stereo-adapted features are combined with shallow stem features to produce left and right context features:

\begin{equation}
    \mathbf{C}_L^i, \mathbf{C}_R^i=\phi_c^i\left(\mathbf{F}_L^i, \mathbf{F}_R^i, \mathbf{S}_L^i, \mathbf{S}_R^i\right),
\end{equation}
where $\mathbf{S}_L^i$ and $\mathbf{S}_R^i$ denote the shallow stem features at scale $i$. The initial recurrent states $\mathbf{h}_0^i$ are then obtained from $\mathbf{C}_L^i$ and the warped right context $\mathcal{W}(\mathbf{C}_R^i,\mathbf{d}_0)$ as in Eq.~\eqref{eq:state_init}.

\paragraph{Full GRU Update Formulation}
Before refinement, each volume is organized into a correlation pyramid of $L$ levels by repeatedly average pooling along the disparity axis with kernel size and stride $2$, so that the spatial resolution is unchanged and one bin of level $l$ spans $2^{l}$ disparities.
At each iteration, local matching evidence is sampled with radius $r$ from the pyramids of the geometry encoding volume $\mathbf{V}_E$ and the all-pairs volume $\mathbf{V}_A$:

\begin{equation}
    \mathbf{L}_E^t=\operatorname{Lookup}\left(\mathbf{V}_E, \mathbf{d}_t, r\right), \quad \mathbf{L}_A^t=\operatorname{Lookup}\left(\mathbf{V}_A, \mathbf{d}_t, r\right),
\end{equation}
where the lookup operator reads, at every level and every pixel, the $2r+1$ correlation values centred on the current disparity rescaled to that level,

\begin{equation}
    \operatorname{Lookup}\left(\mathbf{V}, \mathbf{d}_t, r\right)=\left[\mathbf{V}^l\left(\mathbf{d}_t(\mathbf{p}) / 2^l+\delta, \mathbf{p}\right)\right]_{l, \delta},
\end{equation}
with $l=0,\dots,L-1$ and $\delta=-r,\dots,r$, using linear interpolation along the disparity axis for non-integer indices and concatenating the $L(2r+1)$ values into one vector per pixel.
The concatenated evidence $\mathbf{L}^t = [\mathbf{L}_E^t,\mathbf{L}_A^t]$ is encoded together with the current disparity into a stereo motion feature $\mathbf{G}_S^t = \Phi_S(\mathbf{L}^t,\mathbf{d}_t)$.
At the finest scale, the hidden state is updated by a gated residual rule:

\begin{align}
    \mathbf{g}_t &= \sigma\left( \phi_z([\mathbf{h}_t^0,\mathbf{G}_M^t,\mathbf{G}_S^t]) \right),\\
    \tilde{\mathbf{h}}_{t+1}^0 &= \Phi_R \left( \mathbf{h}_t^0, \mathrm{Up}(\mathbf{h}_{t+1}^1), \mathbf{G}_M^t, \mathbf{G}_S^t \right),\\
    \mathbf{h}_{t+1}^0 &= (1-\mathbf{g}_t)\odot \mathbf{h}_t^0 + \mathbf{g}_t\odot \tilde{\mathbf{h}}_{t+1}^0,
\end{align}
where $\mathbf{g}_t$ is the update gate, $\Phi_R$ denotes the recurrent update operator, and $\mathbf{G}_M^t$ is the monocular surface guidance produced by the SCG module.

The updated hidden state predicts a residual disparity $\Delta \mathbf{d}_t = \phi_d(\mathbf{h}_{t+1}^0)$, and the disparity is updated additively, $\mathbf{d}_{t+1} = \mathbf{d}_t + \Delta \mathbf{d}_t$.

\paragraph{Loss Terms}
The initial disparity is supervised by a Smooth-$L_1$ loss, and the recurrent predictions by an exponentially weighted sequence loss:

\begin{align}
    \mathcal{L}_{init} &= \frac{1}{N} \sum_{\mathbf{p}} \mathrm{Smooth}_{L_1} \left( \mathbf{d}_0(\mathbf{p})-\mathbf{d}^{gt}(\mathbf{p}) \right),\\
    \mathcal{L}_{seq} &= \sum_{t=1}^{T} \gamma^{T-t} \frac{1}{N} \sum_{\mathbf{p}} \left| \mathbf{d}_t(\mathbf{p})-\mathbf{d}^{gt}(\mathbf{p}) \right|,
\end{align}
where $\mathbf{d}^{gt}$ is the ground-truth disparity, the sums run over the $N$ valid pixels, and $\gamma$ is the decay factor. The surface-normal loss $\mathcal{L}_{shape}$ in Eq.~\eqref{eq:total_loss} is averaged over the same valid pixels.

\subsection{Geometry of the Pseudo-Normal Operator}
\label{sec:scg_geometry}

\paragraph{Implementation}
In SCG, the operator of Eq.~\eqref{eq:normals}, $\Phi_n(\mathbf{d})=\mathrm{norm}(-\kappa\nabla\mathbf{d},1)$, uses a finite-difference spatial gradient $\nabla$ and a learnable global scalar $\kappa$, and is applied to the normalized prior $\hat{\mathbf{d}}_M$ and the normalized current disparity $\hat{\mathbf{d}}_t$ at $1/4$ resolution. $\mathcal{L}_{shape}$ applies the same operator with $\kappa=1$ to the full-resolution prediction and ground truth.

\paragraph{Planes Have Constant Pseudo-Normals}
For a pinhole camera with focal length $f_c$ and principal point $(c_u,c_v)$, a point on the 3D plane $n_1X+n_2Y+n_3Z=\delta$ projects to pixel $(u,v)$ with $X=Z(u-c_u)/f_c$ and $Y=Z(v-c_v)/f_c$, so
\begin{equation}
\frac{1}{Z}=au+bv+c
\end{equation}
for constants $a,b,c$ determined by the plane and the intrinsics. Disparity $d=f_cB/Z$, with baseline $B$, is therefore affine in $(u,v)$ on any plane, its gradient is constant, and so is $\Phi_n(\hat{d})$, since Eq.~\eqref{eq:norm} is itself affine in $d$. Depth $Z=1/(au+bv+c)$ is not affine, and $\Phi_n(Z)$ varies over the same plane.

\paragraph{Invariance to the Unknown Mapping}
Let the prior be $d_M=f(d)$ for an unknown increasing $f$. If $f$ is affine, $f(d)=\alpha d+\beta$ with $\alpha>0$, the median and mean-absolute-deviation normalization of Eq.~\eqref{eq:norm} gives $\hat{d}_M=\hat{d}$ exactly. For a nonlinear increasing $f$, $\nabla d_M=f'(d)\,\nabla d$: the gradient keeps its direction, and after normalization its magnitude is scaled by a local factor $r=f'(d)\,a(d)/a(d_M)>0$. With a correct current estimate, $\hat{d}_t=\hat{d}$, write $\kappa\nabla\hat{d}_t=s\,\mathbf{e}$ with slope $s\ge 0$ and unit direction $\mathbf{e}$. The two pseudo-normals are $\mathbf{n}_t\propto(-s\mathbf{e},1)$ and $\mathbf{n}_M\propto(-rs\mathbf{e},1)$, hence
\begin{equation}
\langle\mathbf{n}_M,\mathbf{n}_t\rangle=\frac{1+rs^2}{\sqrt{1+s^2}\,\sqrt{1+r^2s^2}}\ \ge\ \frac{2\sqrt{r}}{1+r},
\end{equation}
where the minimum over $s$ is attained at $s^2=1/r$. Consequently,
\begin{equation}
\mathbf{D}_N\le 1-\frac{2\sqrt{r}}{1+r}
\end{equation}
for any slope and any $\kappa$, e.g., $0.06$ for $r=2$ and $0.2$ for $r=4$. If the two slopes instead point in opposite directions, as for an incorrect depth ordering, the cosine approaches $-1$ and $\mathbf{D}_N$ approaches 2.

\paragraph{Reliability on Transparent and Reflective Regions}
Where the monocular prior is genuinely wrong, e.g., when a glass pane is predicted as the surface behind it or as an arbitrary smooth surface (Appendix~\ref{sec:mono_models}), the pseudo-normals inherit the error. Such errors exceed the bound above, so $\mathbf{D}_N$ flags these pixels as inconsistent. Because $\mathbf{D}_N$ encodes only the magnitude of the disagreement and not a correction direction, it tells the GRU where to correct, while the direction of the update is set by the stereo evidence retrieved from the cost volumes. SCG therefore guides the recurrent refinement rather than constraining it.

\subsection{Efficiency}
\label{sec:efficiency}
Table~\ref{tab:efficiency} compares the inference cost of ARStereo with FoundationStereo on Booster (Q), measured on one RTX 3090 with the same number of iterations.

\begin{table}[t]
    \centering
    {\small
    \setlength{\tabcolsep}{6pt}
        \begin{tabular}{lccc}
            \toprule
            Method & TFLOPs & Time (s) & Memory (GB) \\
            \midrule
            FoundationStereo & 25.73 & 0.98 & 4.91 \\
            ARStereo (Ours)  & \textbf{23.23} & \textbf{0.56} & \textbf{2.56} \\
            \bottomrule
        \end{tabular}
    }
    \caption{Inference cost per Booster (Q) stereo pair on one RTX 3090, with the same number of iterations.}
    \label{tab:efficiency}
\end{table}

\subsection{Additional Training Details}
\label{sec:additional_training_details}
We train ARStereo using a mixture of Scene Flow, ARS, FSD, CREStereo, TranScene, Falling Things, and Virtual KITTI 2. The indexed training pool contains about 1.4M stereo pairs in total. Since the constituent datasets differ substantially in size, we do not concatenate them, but construct each epoch by sampling 50K stereo pairs according to the fixed ratios listed in Table~\ref{tab:training_mixture}. The mixture is resampled at the beginning of every epoch. With a global batch size of 8, each epoch contains 6,250 optimization steps, and the complete 200K-step training schedule corresponds to 32 resampled epochs.

\begin{table}[t]
    \centering
        {\small
            \setlength{\tabcolsep}{4pt}
            \begin{tabular}{lrrr}
                \toprule
                Dataset & Training pool & Ratio & Samples/epoch \\
                \midrule
                Scene Flow       & 35K     & 45\%  & 22.5K \\
                ARS              & 25K     & 10\%  & 5K \\
                FSD              & 1.1M  & 13\%  & 6.5K \\
                CREStereo        & 200K    & 10\%  & 5K \\
                TranScene        & 6.6K      & 10\%  & 5K \\
                Falling Things   & 31K     & 7\%   & 3.5K \\
                Virtual KITTI 2  & 21K     & 5\%   & 2.5K \\
                \midrule
                Total            & 1.4M  & 100\% & 50K \\
                \bottomrule
            \end{tabular}
        }
    \caption{Composition and sampling ratios of the mixed training data.}
    \label{tab:training_mixture}
\end{table}

\paragraph{Choice of the Mixing Strategy}
Table~\ref{tab:mixing_strategy} compares three ways of combining the same seven datasets under an identical model and schedule, so the sampling ratio is the only variable.
\textbf{Strategy A} sets no ratios at all and samples each dataset in proportion to its size.
\textbf{Strategy B} bets on scale: the two largest general corpora, FSD above all, take most of each epoch so that the model learns general scene semantics from as much data as possible, and ARS and TranScene take what is left.
\textbf{Strategy C} is ours: Scene Flow takes the largest share, and ARS and TranScene each get $10\%$ of every epoch (Table~\ref{tab:training_mixture}).

Strategy A is the worst on Booster, on both All and Trans. Strategy C cuts its error by $2.9\%$ over all pixels and by $10.3\%$ on the transparent regions, so the gain is $3.5\times$ stronger where the surfaces are ambiguous. Strategy B lands between the two and recovers only $4.2\%$ on the transparent regions, under half of what Strategy C recovers. The two KITTI columns are unchanged across the three strategies, so the ratios act on Booster while conventional accuracy stays competitive.

Strategy C shows that the mixture has to be balanced by data type rather than by data volume: a general corpus for ordinary matching, and a share for the ambiguous-region data that does not shrink with its size. Strategy A leaves that data a negligible part of each epoch, and Strategy B adds scale, which is not what the ambiguous regions lack.

\begin{table}[t]
    \centering
    {\small
    \setlength{\tabcolsep}{6pt}
        \begin{tabular}{lcccc}
            \toprule
             & \multicolumn{2}{c}{Booster} & \multicolumn{2}{c}{KITTI} \\
            \cmidrule(lr){2-3}\cmidrule(lr){4-5}
            Mixing strategy & All & Trans & 2012 & 2015 \\
            \midrule
            Strategy A        & 2.04 & 5.54 & 2.28 & 2.26 \\
            Strategy B        & 2.00 & 5.31 & 2.29 & 2.27 \\
            Strategy C (Ours) & \textbf{1.98} & \textbf{4.97} & \textbf{2.27} & \textbf{2.24} \\
            \bottomrule
        \end{tabular}
    }
    \caption{Effect of the mixing strategy on the \textbf{baseline model}, without M2SA and SCG, in RMSE over all valid pixels. Lower is better.}
    \label{tab:mixing_strategy}
\end{table}

\begin{figure*}[t]
    \centering
        \includegraphics[width=\textwidth]{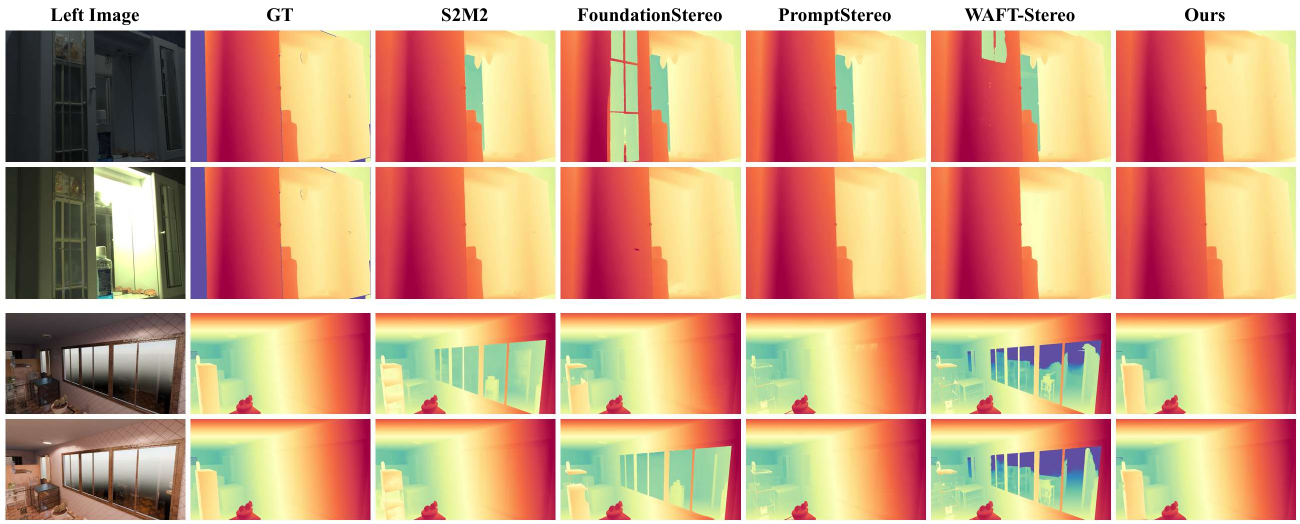}
        \caption{Illumination changes alone alter stereo predictions in non-Lambertian regions. Each pair of rows shows the same scene under two illumination conditions: a real scene from Booster (rows 1-2) and a synthetic scene from our rendering pipeline (rows 3-4).}
        \label{fig:illum_grid}
\end{figure*}

\paragraph{Data Augmentation}
Following RAFT-Stereo~\cite{lipson2021raft}, each training sample is augmented by the composition

\begin{equation}
    \left(\widetilde{I}_L, \widetilde{I}_R, \widetilde{d}\right)=\mathcal{A}_{\text {crop }} \circ \mathcal{A}_{\text {spatial }} \circ \mathcal{A}_{\text {erase }} \circ \mathcal{A}_{\text {color }}\left(I_L, I_R, d\right),
\end{equation}
where $\mathcal{A}_{\mathrm{color}}$ is color jitter, $\mathcal{A}_{\mathrm{erase}}$ is random erasing applied to the right image only, $\mathcal{A}_{\mathrm{spatial}}$ is random rescaling with anisotropic stretch, and $\mathcal{A}_{\mathrm{crop}}$ is fixed-size random cropping. Table~\ref{tab:augmentation} lists all operations and parameters.

\begin{table}[t]
    \centering
    {\small
    \setlength{\tabcolsep}{3pt}
        \begin{tabular}{lcl}
            \toprule
            Operation & Prob. & Parameters \\
            \midrule
            Brightness/contrast/sat. & 1.0 & factor $\in[0.6,1.4]$ \\
            Hue & 1.0 & shift $\in[-0.159,0.159]$ \\
            Asymmetric jitter & 0.2 & independent L/R parameters \\
            Random erase & 0.5 & 1--3 blocks, side $\in[50,100)$\,px \\
            Random scale & 0.8 & $2^{\xi}$, $\xi\sim\mathcal{U}(-0.2,0.5)$ \\
            Anisotropic stretch & 0.8 & $2^{\xi}$ per axis, $\xi\sim\mathcal{U}(-0.2,0.2)$ \\
            Random crop & 1.0 & $384\times768$ \\
            Vertical jitter & 1.0 & $\Delta y_R\in[-2,2]$\,px \\
            \bottomrule
        \end{tabular}
    }
    \caption{Data augmentation operations and parameters.}
    \label{tab:augmentation}
\end{table}

\section{ARS Dataset Details}
\label{sec:ars_details}

\begin{figure*}[t]
    \centering
        \includegraphics[width=\textwidth]{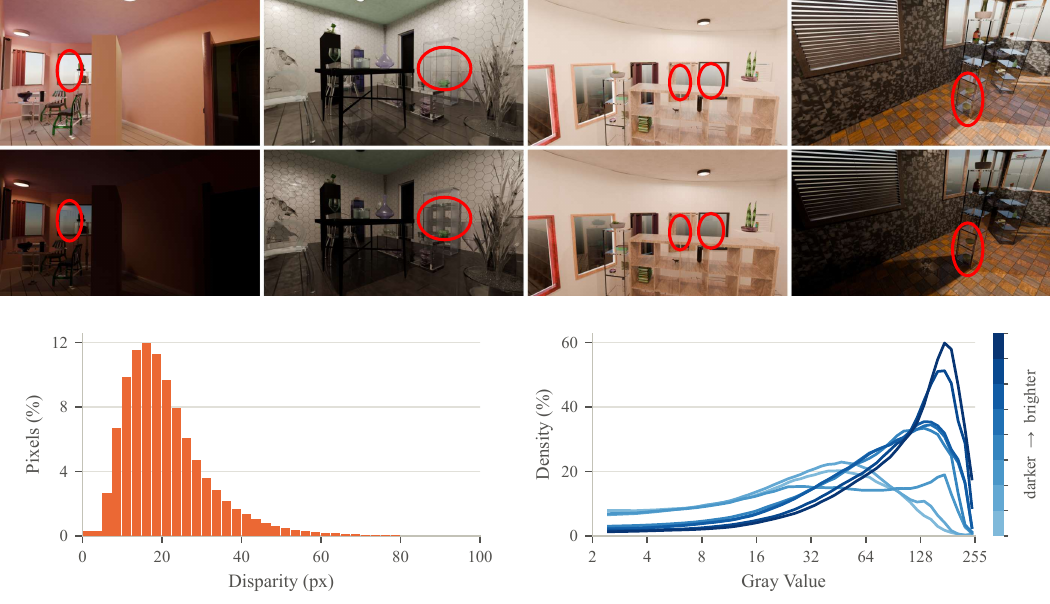}
        \caption{Overview of the ARS dataset.
        \textbf{Top:} four scenes, each shown under two of its illumination conditions; the red circles highlight non-Lambertian regions (mirrors, glass, and specular surfaces) whose appearance changes structurally with illumination, while the geometry and ground truth remain fixed.
        \textbf{Bottom left:} distribution of ground-truth disparities over the dataset.
        \textbf{Bottom right:} gray-value distributions of the rendered images under the different illumination conditions, color-coded from darker to brighter.}
        \label{fig:ars_overview}
\end{figure*}

\subsection{Organization and Statistics}
ARS is structured hierarchically into scenes, stereo viewpoints, and illumination conditions. In total, it contains about 400 scenes and 3.5K stereo viewpoints, yielding about 25K rectified stereo pairs at a resolution of $1280\times720$. The scenes are mostly indoor and rich in glass and mirrors. Within each illumination group, the lighting varies by switching lights on and off and by changing their intensity and the sun direction.

The circled regions in the top row of Figure~\ref{fig:ars_overview} show how that structural change depends on the material. The wall mirrors of the third scene return a different part of the room; the glass cabinet of the second scene and the glass shelf of the fourth shift the balance between what they reflect and what they transmit; and the doorway of the first scene reveals a different extent of the adjacent room.

The bottom-left histogram gives the disparity range. It is unimodal with a mode near $15$--$20$\,px, most of the mass below $40$\,px and a tail that vanishes by roughly $70$\,px. ARS therefore lies well inside the disparity range the cost volume already covers, and contributes ambiguous material to the mixture without widening the search range the network has to handle.

The bottom-right panel measures how far the illumination conditions actually differ. The densities are ordered and separated across the entire 8-bit range: the darker conditions are broad and spread over the low and middle values, while the brighter ones are narrow and concentrated near the top of the range, close to saturation. A group therefore spans the full photometric range.

\subsection{Photometric Augmentation Cannot Replace Multi-Illumination Rendering}
\label{sec:why_multilight}

A natural question is whether the illumination variants of ARS could be replaced by applying photometric augmentation to a single rendering per viewpoint, given that our training pipeline already contains such augmentation (Appendix~\ref{sec:additional_training_details}). The answer is no: photometric augmentation covers low-order, camera-level appearance changes, whereas relighting a non-Lambertian scene changes the spatial structure of the image in a view-dependent way.

Figure~\ref{fig:illum_grid} shows the practical consequence: recent stereo methods change their predictions in glass regions under illumination alone, whereas ARStereo remains stable.

For a Lambertian surface, changing the light intensity simply rescales the image, $I'\approx\alpha I$ --- exactly the regime that brightness, contrast, or gamma augmentation reproduces. A specular lobe, in contrast, depends jointly on the light direction, the viewing direction, and the material, so relighting moves, creates, or removes highlights and mirrored environment content instead of rescaling pixel values.

\paragraph{Why Value Maps Are Not Enough}
All photometric augmentations in Table~\ref{tab:augmentation}, together with gamma and histogram-based variants, are per-pixel value maps $\widetilde{I}(\mathbf{p})=h(I(\mathbf{p}))$, at most modulated by a smooth spatial field. They have no access to the surface normal, the light direction, the viewing direction, or the material, and this alone bounds what they can produce. Take two pixels with equal colors under a base illumination, $I^{(1)}(\mathbf{p})=I^{(1)}(\mathbf{q})$, and a second illumination under which $\mathbf{p}$ enters a specular configuration while $\mathbf{q}$ does not --- a generic situation on non-Lambertian surfaces. Any value map with $I^{(2)}=h(I^{(1)})$ would give

\begin{equation}
    I^{(2)}(\mathbf{p})=h\left(I^{(1)}(\mathbf{p})\right)=h\left(I^{(1)}(\mathbf{q})\right)=I^{(2)}(\mathbf{q}),
\end{equation}
contradicting $I^{(2)}(\mathbf{p})\neq I^{(2)}(\mathbf{q})$. No photometric augmentation, however tuned, can therefore reproduce general non-Lambertian relighting.

The gap widens in stereo. Shared color jitter preserves whatever consistency the input already has, while independent left/right jitter injects value-space discrepancies uncorrelated with geometry and material; neither produces the structured, view-dependent inconsistency that makes these regions ambiguous in the first place.

ARS provides exactly these variations (Figure~\ref{fig:ars_overview}), while photometric augmentation remains complementary rather than redundant: it widens the camera-domain distribution (exposure, color response, and sensor differences) on top of the rendered variation, which is how the two are combined in our training pipeline.

\section{Evaluation Protocol Details}
\label{sec:protocol}

Every benchmark is evaluated on its training split, the split for which ground truth is publicly available. ``Q'' in the main text denotes quarter resolution, used for Booster and Middlebury v3; the remaining benchmarks are evaluated at their native resolution. Baselines are run through the same script from their officially released checkpoints, so no reported number is copied from the original publications.

\subsection{Evaluation Regions}

All and Noc follow the official valid-pixel and occlusion annotations of each benchmark. \textbf{Refl.} on KITTI 2012 denotes the pixels marked in the official reflective-region ground truth; $147$ of the $194$ frames contain such pixels, and only those frames enter the average. \textbf{Trans} on Booster denotes the transparent class of the official material-category annotation shipped with the dataset.

\subsection{RICE Details}
\label{sec:rice_details}

For numerical stability, every $\log d_l(\mathbf{p})$ in Eq.~\eqref{eq:rice} is
evaluated as $\log(\max(d_l(\mathbf{p}),\epsilon))$ with
$\epsilon=10^{-6}$.

The RICE evaluation region, i.e., the set of $N$ pixels averaged in Eq.~\eqref{eq:rice}, is defined as the intersection of valid pixels across all illumination conditions of the same scene. The region is delineated with an evaluation mask, but the metric itself never reads ground-truth disparity values.

The logarithmic formulation makes RICE sensitive to relative rather than absolute disparity changes. In particular, multiplying all predictions at a pixel by the same positive constant $c$ does not change its illumination variation, since
\begin{equation}
\log(cd_l)-\frac{1}{L}\sum_{j=1}^{L}\log(cd_j) = \log d_l-\frac{1}{L}\sum_{j=1}^{L}\log d_j.
\end{equation}
The factor of 100 is used only to improve readability.

Booster is the only one of our benchmarks that re-captures a scene under several illuminations with the geometry and the camera held fixed, which is why RICE is reported on it. We compute RICE independently for each illumination group and then take the unweighted average over all scenes. RICE measures consistency rather than correctness --- a model that is equally wrong under every illumination also scores low --- and is therefore read together with the accuracy metrics.

\paragraph{RICE and Over-Smoothing}
A prediction that collapses an ambiguous region into a smooth surface is stable under relighting, so one may ask whether a low RICE merely reflects smoothness. Table~\ref{tab:rice_smoothing} applies Gaussian smoothing to the predictions of ARStereo on Booster (Q). RICE barely drops while the accuracy collapses, so the low RICE of ARStereo does not come from smoothness.

\begin{table}[t]
    \centering
    {\small
    \setlength{\tabcolsep}{6pt}
        \begin{tabular}{lccc}
            \toprule
            Prediction & RICE & RMSE & BP-3 \\
            \midrule
            ARStereo                     & 0.24 & \textbf{1.63} & \textbf{2.85} \\
            \quad + Gaussian, $\sigma=5$  & 0.23 & 2.11 & 5.33 \\
            \quad + Gaussian, $\sigma=10$ & \textbf{0.22} & 2.68 & 8.29 \\
            \bottomrule
        \end{tabular}
    }
    \caption{Over-smoothed controls on Booster (Q). Smoothing barely changes RICE but sharply degrades accuracy.}
    \label{tab:rice_smoothing}
\end{table}

\section{Additional Ablation Studies}
\label{sec:ablation}

\subsection{Why Not Align Monocular Depth to Absolute Disparity?}
\label{sec:mono_alignment}

\begin{table}[t]
    \centering
        \newcommand{\arsTwoRowCenter}[1]{\raisebox{-0.55\normalbaselineskip}[0pt][0pt]{#1}}
        \setlength{\tabcolsep}{6pt}
            \begin{tabular}{l|cc}
            \hline
            \arsTwoRowCenter{Initialization} & \multicolumn{2}{c}{Booster (Q)} \\
            \cline{2-3}
             & EPE & BP-2 \\
            \hline
            Stereo initial disparity $\mathbf{d}_0$ & 1.52 & 12.00 \\
            Aligned monocular depth (global) & 3.77 & 56.10 \\
            Aligned monocular depth (patch-wise) & 2.49 & 38.31 \\
            Aligned monocular depth (per-pixel) & 1.82 & 27.59 \\
            \hline
            \end{tabular}
        \caption{Stereo initial disparity versus monocular depth aligned to the ground truth by a global, patch-wise, or per-pixel scale and shift on Booster (Q). Lower is better.}
        \label{tab:mono_vs_stereo}
\end{table}

Table~\ref{tab:mono_vs_stereo} compares the initial disparity regressed from the aggregated cost volume with the monocular inverse depth after a global scale-and-shift fit to the ground truth, on Booster at quarter resolution. Even under this most favourable alignment the monocular prior is $2.5\times$ worse in EPE and $4.7\times$ worse in BP-2. The gap between the two ratios is the informative part: an affine fit can absorb only a global scale and offset, so what remains is structural rather than a calibration error, and it is large enough to push the majority of pixels past the two-pixel threshold while the mean stays comparatively low. Local fits narrow the gap but do not close it: aligning the prior to the ground truth in $H/4\times W/4$ windows, patch-wise or per pixel, beats the global fit but still trails $\mathbf{d}_0$. MonSter, in contrast, both fits and refines its per-pixel alignment with stereo evidence, so its aligned depth no longer reflects the prior alone. Injecting the monocular prediction as an absolute disparity prior would therefore import this structural error into the initialization, which the stereo branch already provides far more cleanly.

\begin{figure}[t]
    \centering
    \includegraphics[width=\columnwidth]{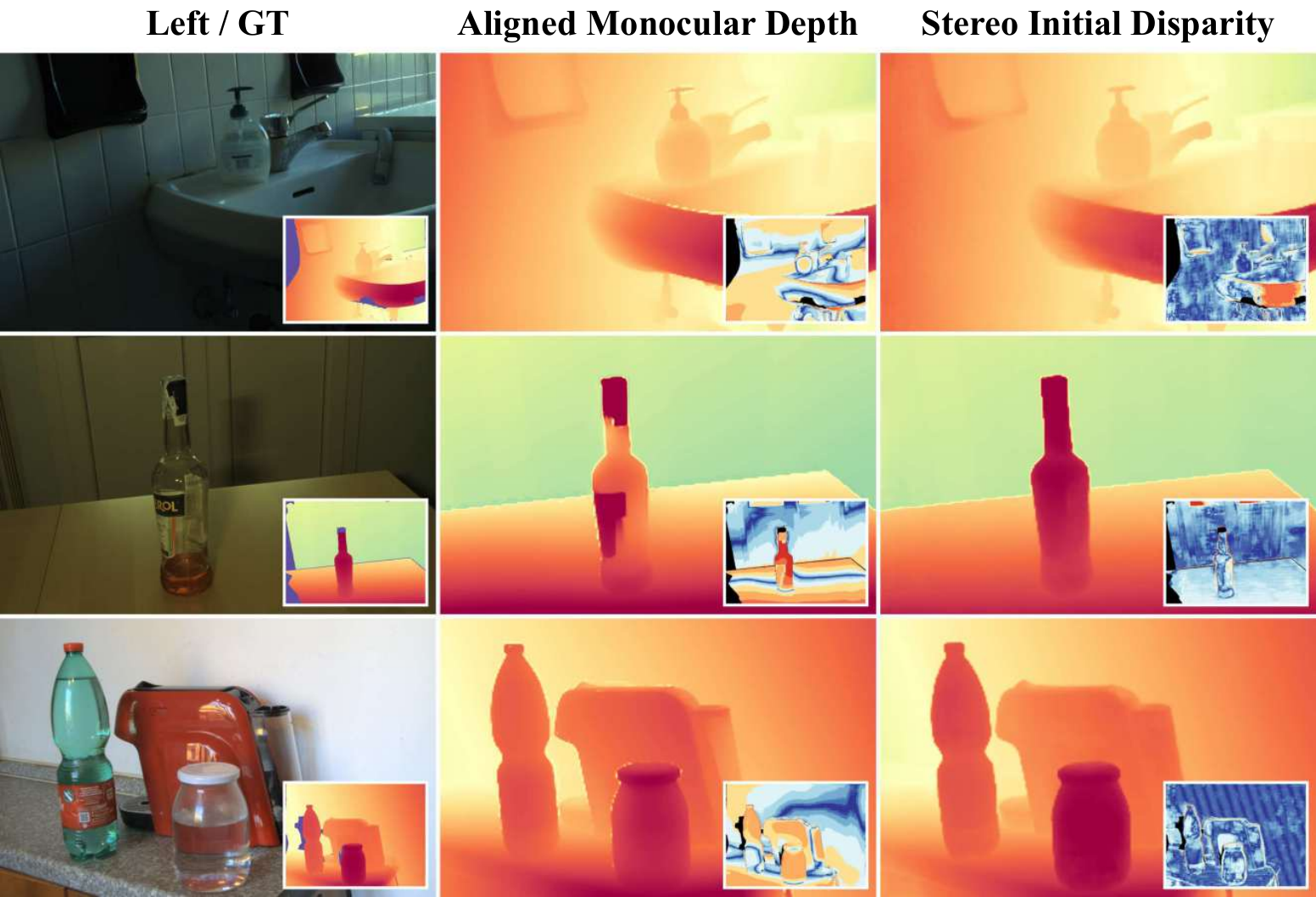}
    \caption{Aligned monocular depth vs.\ stereo initial disparity on Booster scenes dominated by transparent and specular objects.}
    \label{fig:mono_vs_stereo}
\end{figure}

Figure~\ref{fig:mono_vs_stereo} compares the two initializations visually: each row shows the left image with the ground-truth disparity inset, the aligned monocular depth, and the stereo initial disparity, the latter two with their MAE maps inset. The largest monocular errors fall on the transparent and specular objects where a prior would matter most.

\subsection{Consistency of Monocular Priors Across Models}
\label{sec:mono_models}

\begin{figure*}[t]
    \centering
    \includegraphics[width=\textwidth]{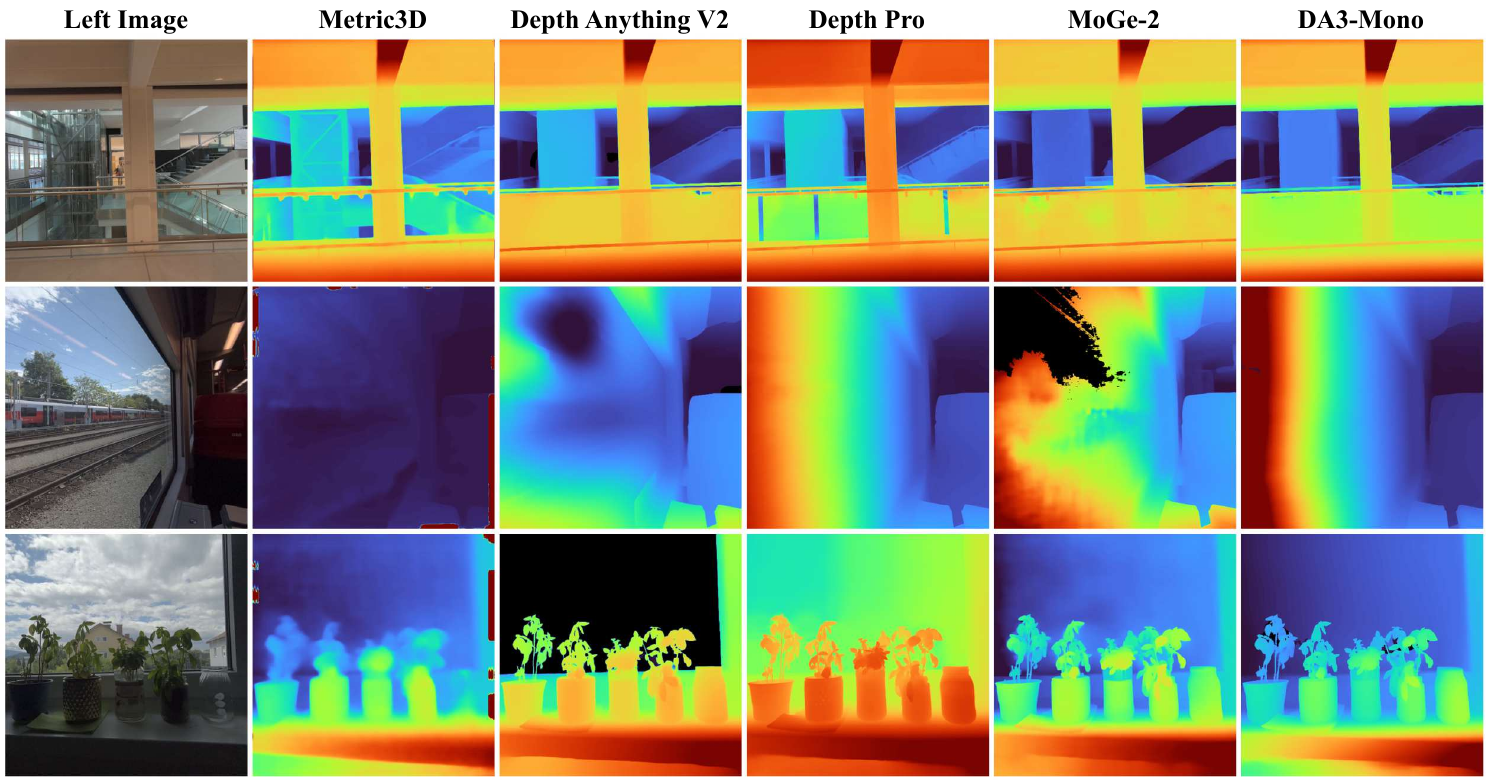}
    \caption{Monocular depth predictions of five recent models on real-world scenes containing transparent and reflective surfaces.}
    \label{fig:mono_depth_grid}
\end{figure*}

Figure~\ref{fig:mono_depth_grid} applies five recent monocular models to the same real-world scenes. On opaque structure their predictions are almost interchangeable: in the first row all five recover the column, the balustrade, and the floor with the same layout. They diverge only where the surface is transparent or reflective. Looking out through the train window (second row), one model collapses the view to a nearly constant depth, others read the glass as a smooth surface receding to one side, and one leaves part of the region invalid; none separates the glass plane from the scene behind it. In the third row the window is again assigned an arbitrary depth, invalid in one prediction and a mid-distance surface in another.

Two properties of this failure matter for our design. It is not noise but a confident, piecewise-smooth surface, so it cannot be identified from the monocular output alone; and it does not disappear with a stronger backbone, since the most recent model in the comparison fails on the same regions as the earliest. A monocular prior therefore cannot resolve these regions on its own, which is consistent with the ablation in Table~\ref{tab:ablation_orthogonal}, where upgrading the monocular backbone alone yields a smaller gain than adapting the prior with M2SA.

\subsection{Data versus Architecture}
\label{sec:data_vs_arch}

\paragraph{Attribution within the Ablation}
Table~\ref{tab:attribution} regroups Rows 1, 2, 7, and 8 of Table~\ref{tab:ablation_orthogonal}. In the full model, removing the architecture or ARS costs about the same on All ($0.35$ vs.\ $0.33$) and on RICE ($0.25$ vs.\ $0.24$), while ARS matters more on Trans ($1.28$ vs.\ $0.83$). The two are complementary.

\begin{table}[t]
    \centering
    {\small
    \setlength{\tabcolsep}{6pt}
        \begin{tabular}{lccc}
            \toprule
            Booster (Q) & All & Trans & RICE \\
            \midrule
            Baseline (Row 1)          & 2.10 & 6.25 & 0.55 \\
            ARS only (Row 2)          & 1.98 & 4.97 & 0.49 \\
            Architecture only (Row 7) & 1.96 & 5.42 & 0.48 \\
            Full (Row 8)              & \textbf{1.63} & \textbf{4.14} & \textbf{0.24} \\
            \bottomrule
        \end{tabular}
    }
    \caption{Contribution of the training data and the architecture, regrouped from Table~\ref{tab:ablation_orthogonal}.}
    \label{tab:attribution}
\end{table}

\paragraph{Baselines Fine-Tuned on Our Mixture}
To separate the data effect from the architecture effect, we fine-tune PromptStereo and FoundationStereo for 50K steps on our full training mixture, including ARS (Table~\ref{tab:finetune}). ARS helps both, yet ARStereo still leads on all three metrics.

\begin{table}[t]
    \centering
    {\small
    \setlength{\tabcolsep}{6pt}
        \begin{tabular}{lccc}
            \toprule
            Booster (Q) & All & Trans & RICE \\
            \midrule
            PromptStereo          & 2.09 & 6.23 & 0.47 \\
            \quad + fine-tuned    & 1.75 & 4.64 & 0.37 \\
            FoundationStereo      & 2.79 & 8.40 & 0.65 \\
            \quad + fine-tuned    & 1.98 & 5.25 & 0.41 \\
            ARStereo (Ours)       & \textbf{1.63} & \textbf{4.14} & \textbf{0.24} \\
            \bottomrule
        \end{tabular}
    }
    \caption{Baselines fine-tuned for 50K steps on our full training mixture.}
    \label{tab:finetune}
\end{table}

\paragraph{ARS on Conventional Benchmarks}
Table~\ref{tab:ars_conventional} compares the full model with Row 7 of Table~\ref{tab:ablation_orthogonal}, trained without ARS. Targeted training on ARS preserves general stereo capability.

\begin{table}[t]
    \centering
    {\small
    \setlength{\tabcolsep}{6pt}
        \begin{tabular}{lcc}
            \toprule
            RMSE (All/Noc) & w/ ARS & w/o ARS \\
            \midrule
            KITTI 2015      & \textbf{2.20}/\textbf{2.17} & 2.21/2.18 \\
            Middlebury 2021 & \textbf{2.83}/\textbf{2.56} & 2.84/2.57 \\
            \bottomrule
        \end{tabular}
    }
    \caption{Full model with and without ARS on conventional benchmarks.}
    \label{tab:ars_conventional}
\end{table}

\paragraph{M2SA in the Presence of SCG}
Table~\ref{tab:m2sa_scg} removes each module from the full model on conventional benchmarks. SCG costs $0.02$\,px here but saves $0.25$\,px on Booster Trans (Rows 5 and 8 of Table~\ref{tab:ablation_orthogonal}). Both modules draw on the same prior, so either alone captures most of the gain over Row 3 and removing one costs little; with SCG present, M2SA still lowers the Noc RMSE.

\begin{table}[t]
    \centering
    {\small
    \setlength{\tabcolsep}{6pt}
        \begin{tabular}{lcc}
            \toprule
            RMSE (Noc) & KITTI 2015 & Middlebury 2021 \\
            \midrule
            Full model    & 2.17 & 2.56 \\
            \quad w/o SCG  & \textbf{2.15} & \textbf{2.54} \\
            \quad w/o M2SA & 2.21 & 2.62 \\
            \bottomrule
        \end{tabular}
    }
    \caption{Removing SCG or M2SA from the full model on conventional benchmarks.}
    \label{tab:m2sa_scg}
\end{table}

\subsection{Qualitative Effect of the SCG Module}
\label{sec:scg_qual}

\begin{figure}[!tb]
    \centering
    \includegraphics[width=\columnwidth]{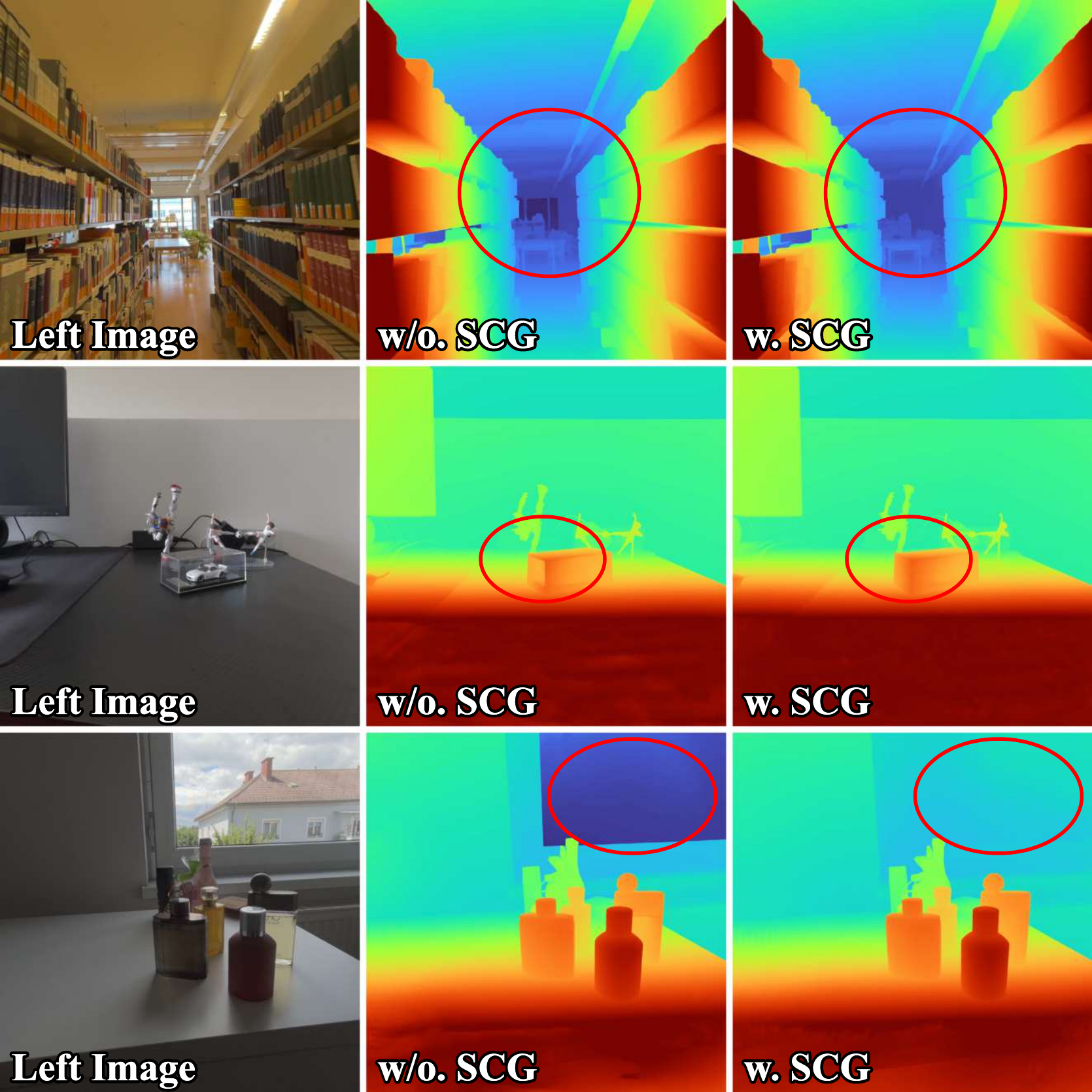}
    \caption{Qualitative ablation of the SCG module on the SVD dataset. Red circles mark the affected regions.}
    \label{fig:scg_qual}
\end{figure}

Figure~\ref{fig:scg_qual} complements the module ablation in Table~\ref{tab:ablation_orthogonal} with a visual comparison between the full model and the variant without SCG. Without SCG, the predicted disparity deviates from plausible surface shapes exactly where matching is ambiguous: the far end of the corridor degenerates into blurred structures, the transparent display case is reconstructed with a bulging front face, and the see-through window is predicted as a spuriously distant region detached from the wall. SCG steers the recurrent refinement toward locally consistent surface orientations, recovering all three as coherent surfaces while leaving the correctly matched regions unchanged.

\section{Additional Qualitative Results}
\label{sec:qual}
\begin{figure*}[p]
    \centering
        \includegraphics[width=\textwidth]{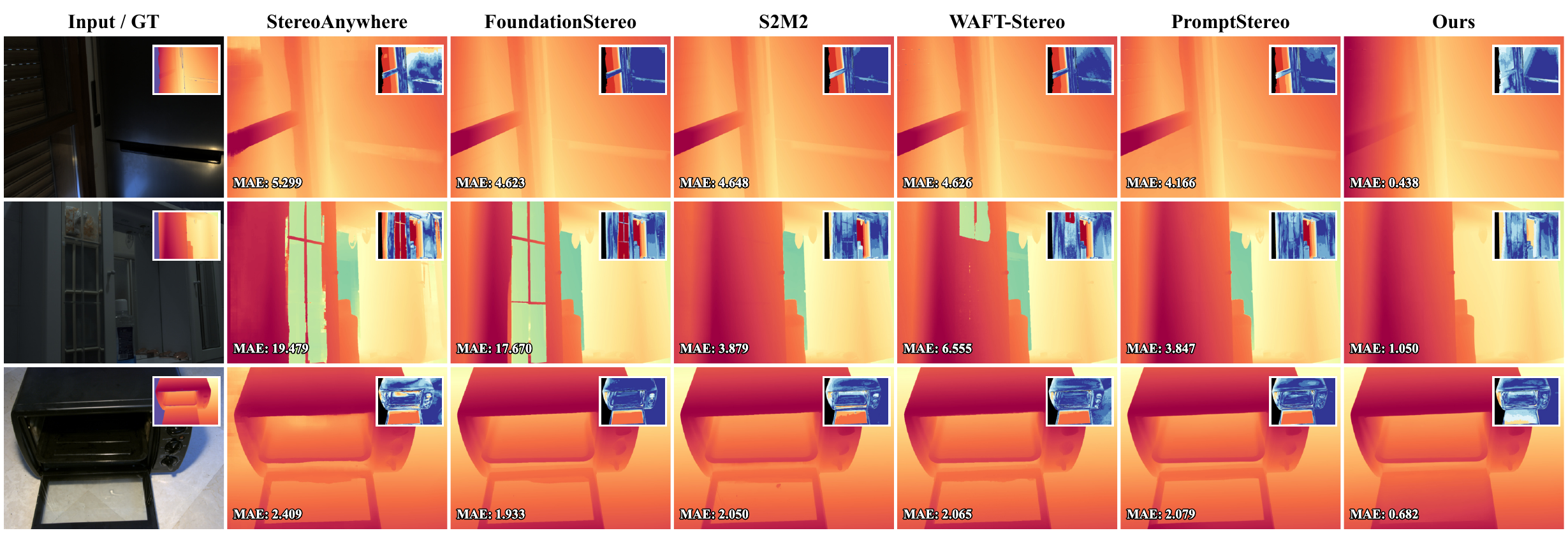}
        \caption{Zero-shot qualitative comparison on Booster, with the
        whole-image MAE (px) reported in each panel.}
        \label{fig:booster_qual}
\end{figure*}

Figure~\ref{fig:booster_qual} compares ARStereo with five state-of-the-art stereo matching models on the Booster dataset. ARStereo successfully leverages monocular geometric priors to recognize non-Lambertian surfaces and recover their correct disparity structures, whereas existing methods tend to be distracted by reflections or transmitted backgrounds. As shown by the MAE maps, this improvement is not achieved by sacrificing performance in conventional regions. Instead, ARStereo consistently reduces prediction errors across the entire image while maintaining accurate reconstruction of surrounding Lambertian structures, demonstrating its robustness and strong zero-shot generalization.

\begin{figure*}[p]
    \centering
        \includegraphics[width=\textwidth]{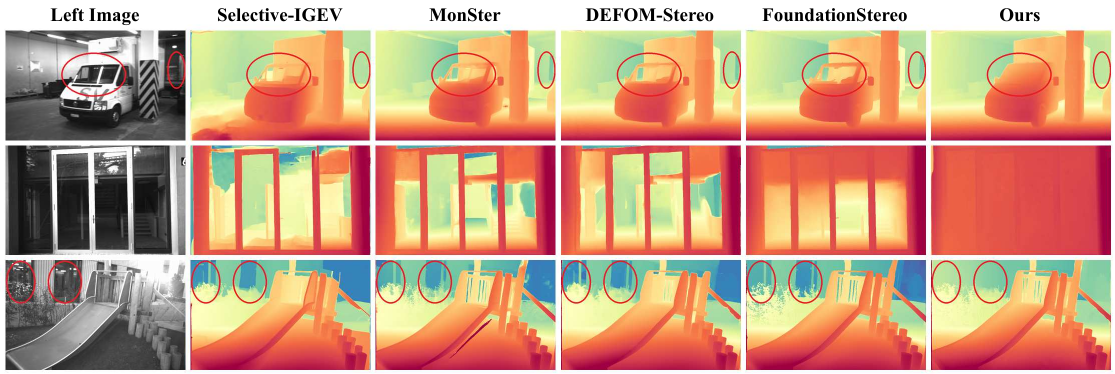}
        \caption{Zero-shot qualitative comparison on ETH3D.}
        \label{fig:eth3d_qual}
\end{figure*}

Figure~\ref{fig:eth3d_qual} turns to ETH3D, whose grayscale imagery differs substantially from the training domain; since its ground truth excludes glass, we compare on it only qualitatively. Ambiguous structures such as the glass door are fragmented by most prior methods but stay intact in ours, indicating that the surface-level monocular guidance transfers beyond color inputs.

\begin{figure*}[p]
    \centering
        \includegraphics[width=0.92\textwidth]{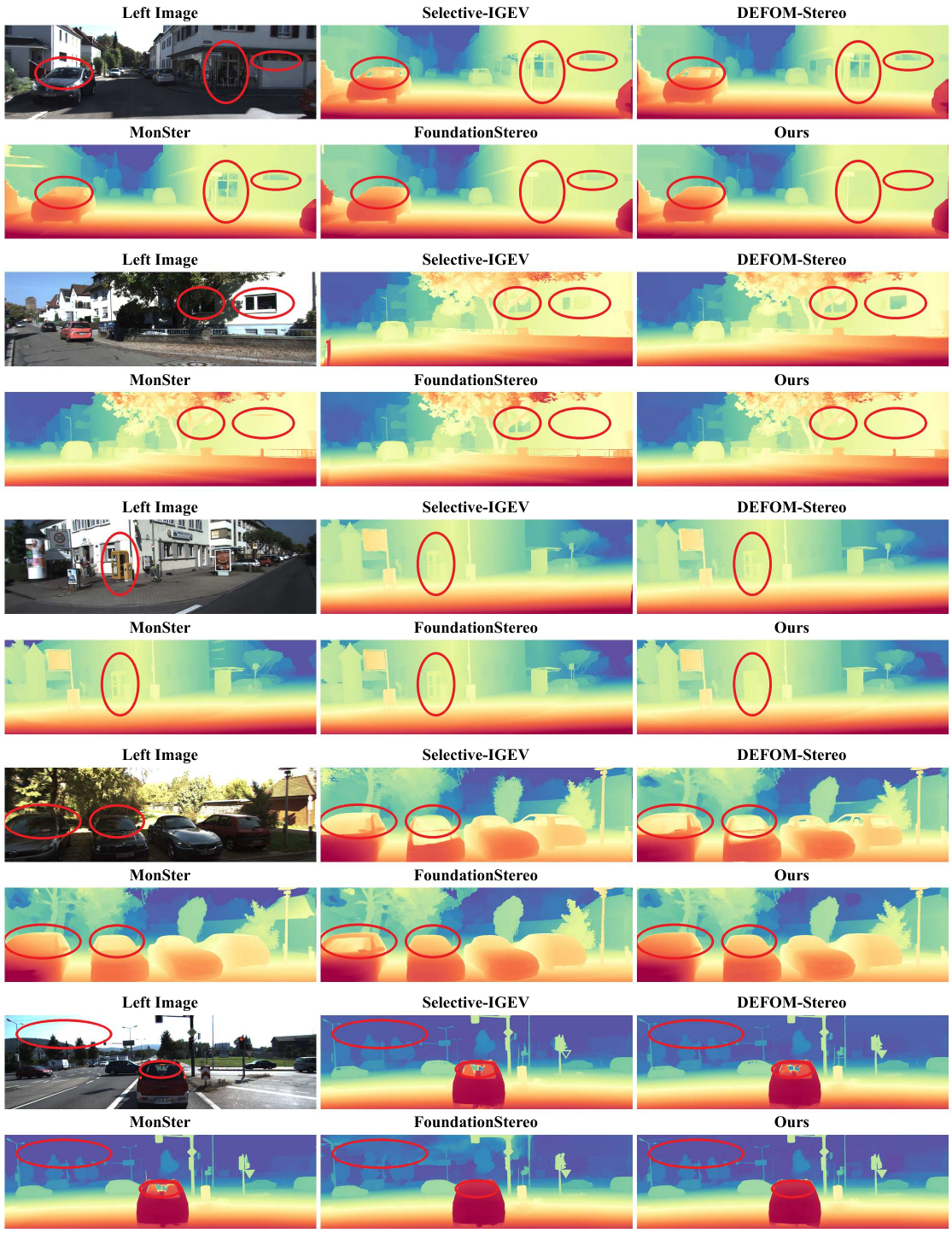}
        \caption{Zero-shot qualitative comparison on KITTI 2012 and KITTI 2015.}
        \label{fig:kitti2012_qual}
\end{figure*}

Figure~\ref{fig:kitti2012_qual} compares zero-shot predictions on driving scenes. All methods behave similarly on ordinary road structures, and the differences concentrate on reflective shop windows, glass facades, and car windows, mirroring the quantitative gains on the reflective regions of KITTI 2012 reported in Table~\ref{tab:booster_kitti}. The KITTI 2015 scene in the last row isolates the failure mode: several methods match through the rear windscreen of the leading car to the background, carving a hole into the vehicle, whereas ARStereo keeps the window on the car surface.

\begin{figure*}[p]
    \centering
        \includegraphics[width=\textwidth]{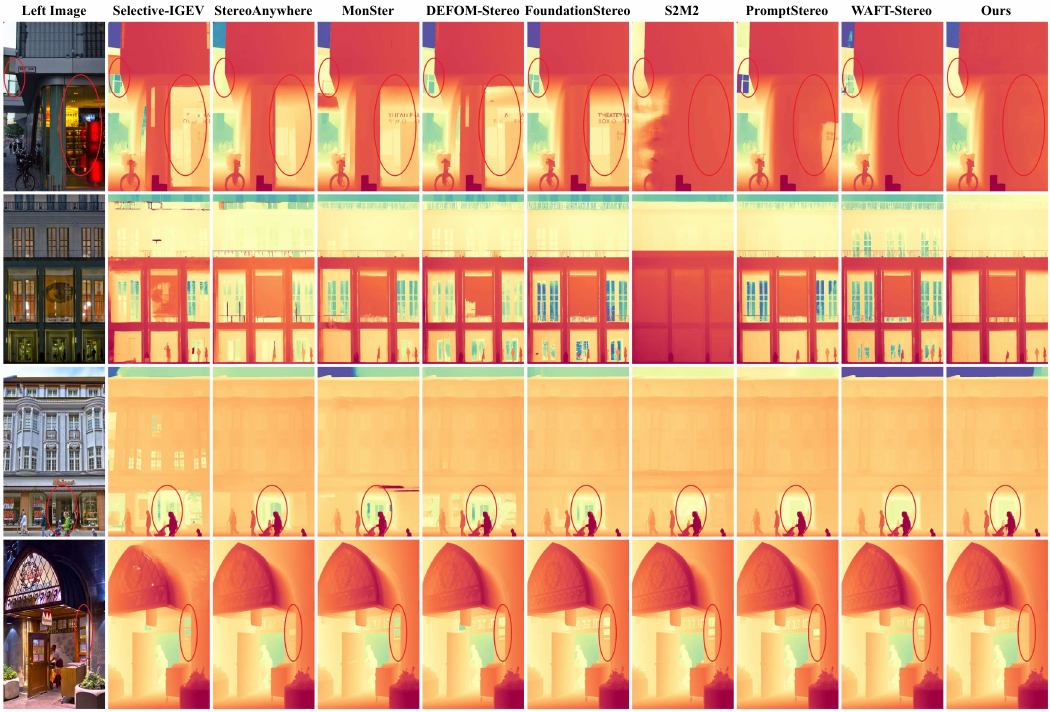}
        \caption{Zero-shot qualitative comparison on real-world stereo pairs
        from Flickr1024.}
        \label{fig:flickr}
\end{figure*}

Figure~\ref{fig:flickr} presents zero-shot comparisons on real-world stereo pairs from Flickr1024, dominated by glass storefronts and reflective facades. Prior methods frequently produce holes, streaks, or mutually inconsistent disparities on these surfaces, while ARStereo reconstructs them as coherent surfaces without sacrificing the accuracy of the surrounding structures.

\section{Limitations}
\label{sec:limitations}

This work is a first exploration of how a monocular geometry prior can be exploited for stereo matching, and several factors remain entangled in our design. SCG is the clearest example. Its guidance is built from pseudo-normals that we derive from the monocular depth map, so the normals inherit whatever geometric inconsistency that depth prediction carries, and the benefit we measure mixes the effect of the normal-consistency constraint itself with the effect of the depth-to-normal conversion. A cleaner setting would take the normals from a model that predicts them directly, either a dedicated surface-normal estimator or a depth model with a normal head. This would remove the conversion from the loop and isolate the normal-consistency constraint, which we leave to future work.

\end{document}